\documentclass[10pt,twocolumn,letterpaper]{article}

\usepackage[pagenumbers]{cvpr}

\usepackage{array}
\usepackage{colortbl}
\usepackage{multirow}
\usepackage{placeins}
\usepackage{tcolorbox}

\definecolor{cvprblue}{rgb}{0.21,0.49,0.74}
\usepackage[breaklinks,colorlinks,allcolors=cvprblue]{hyperref}

\newcommand{\prismarxiv}{}
\title{PRISM: Persistent Recursive Implicit Stream Memory\\
for Gaming VLA}
\hypersetup{
    pdftitle={PRISM: Persistent Recursive Implicit Stream Memory for Gaming VLA},
    pdfauthor={Kailing Li, Ruoxuan Zhang, Zheyuan Zhou, Liang Du, Yuqian Fu,
        Lechao Zhang, Boyang Chu, Zixun Sun, Xiaoling Wang, Tianwen Qian}
}

\author{%
    \begin{tabular}{@{}c@{\hspace{1em}}c@{\hspace{1em}}c@{\hspace{1em}}c@{\hspace{1em}}c@{}}
        Kailing Li\textsuperscript{1,2}\footnotemark[1]
        & Ruoxuan Zhang\textsuperscript{3,2}\footnotemark[1]
        & Zheyuan Zhou\textsuperscript{4,2}\footnotemark[1]
        & Liang Du\textsuperscript{2}
        & Yuqian Fu\textsuperscript{5} \\
        Lechao Zhang\textsuperscript{1}
        & Boyang Chu\textsuperscript{6,2}
        & Zixun Sun\textsuperscript{2}\footnotemark[2]
        & Xiaoling Wang\textsuperscript{1}\footnotemark[2]
        & Tianwen Qian\textsuperscript{1}\footnotemark[2]
    \end{tabular}\\[0.45em]
    {\normalsize\textsuperscript{1}East China Normal University\quad
    \textsuperscript{2}Tencent}\\
    {\normalsize\textsuperscript{3}Jilin University\quad
    \textsuperscript{4}Zhejiang University}\\
    {\normalsize\textsuperscript{5}King Abdullah University of Science and Technology}\\
    {\normalsize\textsuperscript{6}University of Science and Technology of China}
}

\makeatletter
\g@addto@macro\@maketitle{
\begin{minipage}{\textwidth}
    \centering
    \captionsetup{type=figure}
    \includegraphics[width=\linewidth]{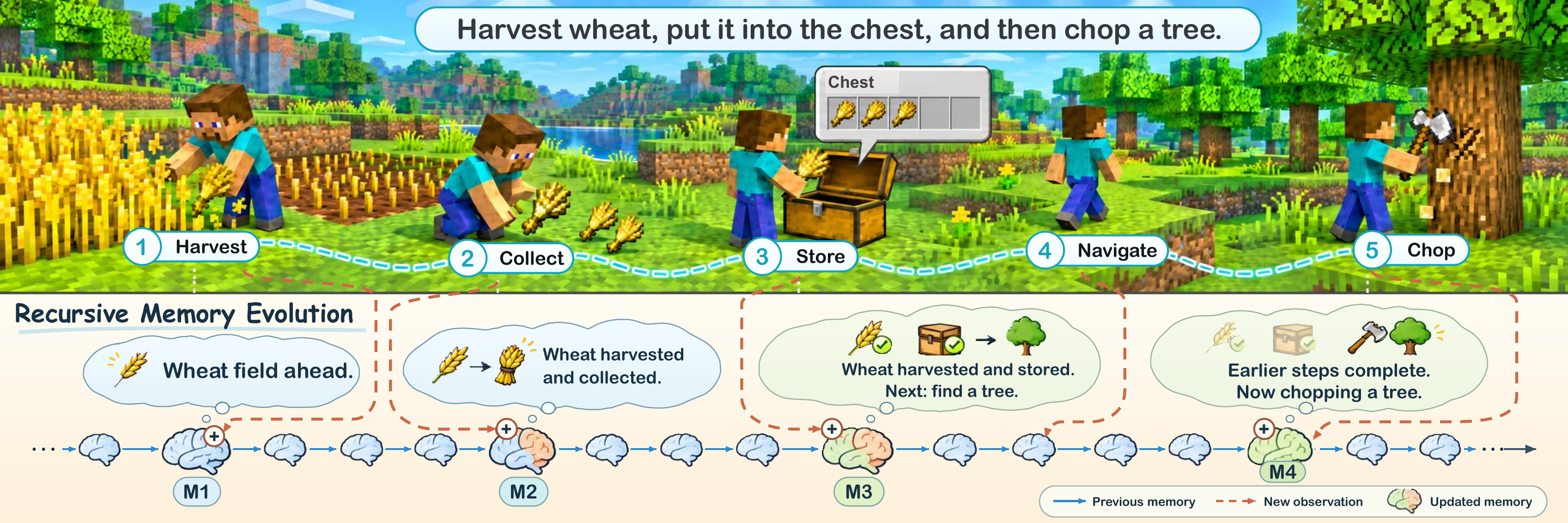}
    \caption{Recursive memory in PRISM. The Minecraft schematic shows how new observations update memory to retain events and progress across subtasks. Thought bubbles depict the information compressed into these implicit memory tokens.}
    \label{fig:teaser}
\end{minipage}
\vspace{0.6em}
}
\makeatother

\begin{document}
\renewcommand{\thefootnote}{\fnsymbol{footnote}}
\maketitle
\footnotetext[1]{Equal contribution.}
\footnotetext[2]{Corresponding authors.}
\renewcommand{\thefootnote}{\arabic{footnote}}

\begin{abstract}
Vision-language-action (VLA) agents in 3D games need to retain past cues and track task progress, yet processing long visual histories increases latency and hinders real-time control.
Existing approaches struggle to preserve this history in compact representations that can be updated continuously.
Inspired by human memory's selective retention and forgetting across timescales, we present PRISM (Persistent Recursive Implicit Stream Memory), a memory-augmented VLA framework for real-time game control.
Its Recursive Memory-Former (ReMe-Former) uses task instructions and stored memory to encode observations and executed actions into latent memory tokens.
With GRU-style gated updates, short-term memory frequently incorporates new evidence, while long-term memory consolidates the short-term state less frequently to retain earlier events and task progress.
Through multigranular history QA from gameplay videos, ReMe-Former learns task-conditioned compression and selective recurrent updates to maintain persistent implicit memory.
Experiments show that PRISM achieves 59.0\% success on MCU All and 44.5\% on MineDojo, exceeding the strongest baselines, and leads on other in-domain tasks and OOD evaluation, highlighting the value of our stream memory.
\ifdefined\prismarxiv
The project page is at \url{https://teacher-tom.github.io/prism/}.
\else
Code and model will be released after review.
\fi
\end{abstract}
\par

\section{Introduction}
\label{sec:intro}

3D games provide diverse, interactive environments for developing generalist embodied agents~\cite{sima2025sima2,wang2025gametars}.
Their varied scenes, objectives, and evolving dynamics require agents to coordinate visual perception, planning, and control.
Recent vision-language-action (VLA) models have advanced instruction following through visual perception and native keyboard-and-mouse control~\cite{tan2025lumine,zhang2026gamescaling,tang2026histeve}.
Tasks such as exploration and multistage combat unfold over multiple subtasks, so completing later stages requires retaining earlier observations and tracking task progress over tens of seconds.
At the same time, the game continues to evolve during inference, demanding frequent observations and low-latency action generation.
Although a longer visual history provides the needed context, its growing token count increases inference cost and response latency.
Game VLA agents therefore need to preserve task-relevant history within the limited context budget imposed by real-time control.

Existing approaches manage this budget by limiting the temporal span of history or compressing its representation.
Sliding windows preserve recent scene detail and interactions but discard earlier evidence as new observations arrive~\cite{wang2025gametars,tan2025lumine}.
To extend the accessible history, textual memories retain reasoning traces, event summaries, and records of task progress and world state~\cite{wang2025gametars,tan2025lumine,tang2026histeve}.
Although these descriptions support planning, visual evidence omitted during verbalization is unavailable to later decisions.
Visual compression instead reduces redundancy through keyframe selection~\cite{zeng2026kemo,yang2026eventvla}, visual token pruning~\cite{zhou2026mainvla,yang2025efficientvla,wang2026specprunevla}, and token aggregation or merging~\cite{li2025cogvla,ye2025teamvla}.
These operations lower input cost but can discard spatiotemporal evidence.
More fundamentally, visual selection and aggregation alone struggle to organize observations across time into compact, higher-level abstractions of event evolution, state changes, and task progress.
Preserving evidence for later decisions therefore requires retaining more visual tokens, limiting further compression.
These tradeoffs raise a central question: \textbf{how can game VLA agents continuously compress their history into task-relevant abstractions while preserving key visual evidence within a fixed token budget?}

Human memory selectively retains information relevant to current goals, with attention guiding what is encoded~\cite{aly2016attention}.
It organizes continuous experience into meaningful events~\cite{zacks2007event} and integrates information across multiple timescales, from local sensory changes to longer event sequences~\cite{hasson2008hierarchy}.
Forgetting can also reduce the influence of outdated information on decisions, helping behavior adapt as the environment changes~\cite{richards2017persistence}.
Inspired by these principles, we introduce \textbf{PRISM} (Persistent Recursive Implicit Stream Memory), a memory-augmented VLA framework for real-time game control.
To organize dispersed visual evidence into task-relevant abstractions, its \textbf{Recursive Memory-Former (ReMe-Former)} uses a separate vision-language model to interpret observations and executed actions in the context of the task instruction and stored memory.
Learned queries~\cite{li2023blip2} compress these contextualized features into a fixed set of memory tokens, keeping the representation compact as history grows.
To enable selective retention and forgetting as in human memory, we further introduce GRU-style update and reset gates that regulate how new evidence is integrated with previous states.
The updated states feed back into subsequent encoding, allowing accumulated experience to guide what new information is compressed.
ReMe-Former maintains \textbf{dual-timescale recurrent memory}: short-term memory updates frequently to preserve recent detail, while long-term memory updates less frequently, recursively integrating the latest short-term state with its own previous state to retain events and task progress.
We train ReMe-Former to selectively retain task-relevant evidence using multigranular history QA from gameplay videos and real-world videos.
To support low-latency control, ReMe-Former updates memory asynchronously while the policy generates actions from the current image, instruction, and memories.
PRISM thus combines persistent task-relevant memory with real-time control under a fixed context budget.

Extensive experiments show that PRISM improves overall closed-loop performance across in-domain and unseen games, with larger gains on memory-dependent long-horizon tasks while maintaining low inference latency.
Our contributions are:
\begin{itemize}
    \item We introduce \textbf{PRISM}, a VLA framework that integrates persistent implicit memory into an action policy and runs memory updates asynchronously with action generation for real-time game control.
    \item We develop \textbf{ReMe-Former}, combining memory-conditioned encoding, query-based compression, and gated updates at two timescales. We further train it with multigranular history QA for task-conditioned compression and recurrent retention.
    \item Experiments show that PRISM achieves SOTA performance across diverse in-domain and unseen game tasks, while retaining task-relevant history with low latency.
\end{itemize}

\begin{figure*}[!t]
    \centering
    \includegraphics[width=\textwidth]{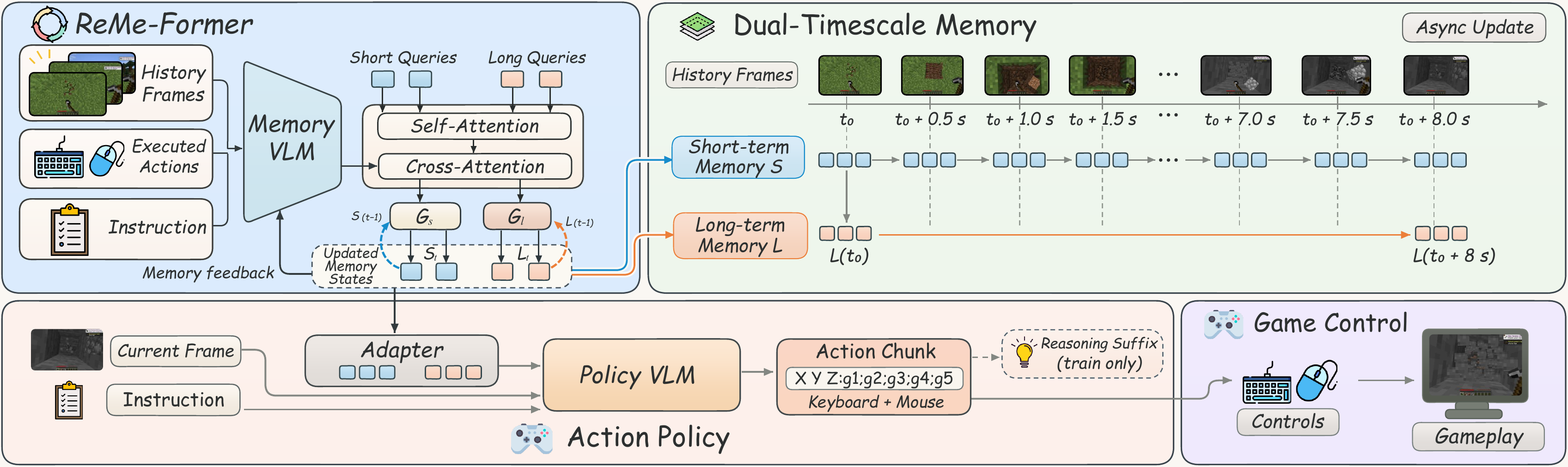}
    \caption{PRISM overview. Recursive Memory-Former (ReMe-Former) combines a memory VLM, query-based compression, gated updates, and memory feedback to maintain short- and long-term states. The two states follow different update schedules. The action policy reads the latest committed states through an adapter, together with the current image and task instruction, to generate controls. Memory updates run asynchronously with action generation.}
    \label{fig:prism_overview}
\end{figure*}

\section{Related work}
\label{sec:related_work}

\subsection{Game vision-language-action agents}
\label{sec:rw_game_vla}

Game VLA agents translate visual observations and language instructions into native keyboard-and-mouse controls.
Game-TARS and GameScaling study scalable pretraining across diverse environments~\cite{wang2025gametars,zhang2026gamescaling}, while Lumine~\cite{tan2025lumine} combines visual control with adaptive reasoning.
3A-VLA~\cite{zhou2026mainvla} grounds action learning in intention and environment abstractions, whereas GameWAM~\cite{guo2026gamewam} jointly generates future observations and executable controls.

JARVIS-1~\cite{wang2025jarvis1} augments a multimodal planner with past experience, and HiSTEVE~\cite{tang2026histeve} maintains structured progress memory for subtask selection.
PRISM supplies the action policy with compact recurrent states and updates memory asynchronously with action generation.

\subsection{Memory and visual history compression}
\label{sec:rw_memory}

Game agents commonly rely on short visual windows or textual records~\cite{wang2025gametars,tan2025lumine,tang2026histeve}, leaving efficient learned memory underexplored.
Embodied VLA research explores both visual compression and persistent states.
KEMO~\cite{zeng2026kemo} selects keyframes from task-relevant changes, while CogVLA~\cite{li2025cogvla} uses instruction-conditioned aggregation and pruning.
SpecPrune-VLA~\cite{wang2026specprunevla} selects visual tokens using historical context and attention.
These methods reduce input cost but can discard spatiotemporal evidence.
For learned memory, $\mu$VLA~\cite{cherepanov2026muvla} propagates states through policy-backbone self-attention, and HAMLET~\cite{koo2026hamlet} aggregates moment tokens initialized by time-contrastive learning.
ReMem-VLA~\cite{li2026rememvla} updates frame- and chunk-level recurrent queries with fixed exponential moving averages, trained through action prediction and past-observation reconstruction.
However, action and reconstruction objectives supervise retention only indirectly.
PRISM instead pretrains a novel memory module through history QA for task-relevant retention, with a dedicated VLM, query-based compression, and learnable gating that controls information retention and forgetting.

\section{Method}
\label{sec:method}

\subsection{Task formulation}
\label{sec:task_formulation}

We study 3D game control from natural language instructions.
Given an instruction $g$, the agent generates native keyboard-and-mouse controls from the current image $I_t$ and interaction history $\mathcal H_{t^-}$.
Here, $I_t$ is a single frame captured at time $t$, while $\mathcal H_{t^-}$ contains earlier images and controls completed by time $t$.
Since the environment is partially observable, the policy must use history to track events and task progress.
At each decision step, it predicts a sequence $\mathbf A_t=(a_{t,1},\ldots,a_{t,N_t})$.
Each control interval $a_{t,j}=(\Delta x_{t,j},\Delta y_{t,j},\mathcal K_{t,j},\delta_{t,j})$ specifies mouse increments, a set of held keys and mouse buttons, and duration $\delta_{t,j}>0$.
The agent continually updates its decisions from new observations in closed-loop interaction, adding completed controls to its history.
The goal is to complete multistage instructions under context and latency constraints.

\subsection{Overview}
\label{sec:method_overview}

As shown in \cref{fig:prism_overview}, PRISM couples a Recursive Memory-Former (ReMe-Former) with a memory-conditioned action policy.
ReMe-Former combines memory-conditioned encoding, query-based compression, and gated updates to maintain the Dual-Timescale Memory, which comprises short- and long-term states.
The short-term state integrates recent visual and action context through frequent updates, while the long-term state consolidates short-term memory less frequently to retain earlier events and task progress across subtasks.
The memory VLM and Policy VLM are both initialized from Qwen3.5-4B~\cite{qwen3.5} and maintain independent parameters.
At each decision step, the action policy reads the latest committed memory through a reading adapter and combines it with the current image and task instruction to generate actions.
In parallel, ReMe-Former updates memory from incoming observations and completed controls, committing the resulting states for subsequent decisions.
Because the Policy VLM reads previously committed memory states, it can execute asynchronously with ReMe-Former without waiting for the current memory update.

\subsection{Recursive Memory-Former (ReMe-Former)}
\label{sec:reme_former}

To retain earlier events and task progress within a fixed token budget, ReMe-Former compresses new observations and executed actions together with stored memory, then merges the resulting tokens with previous states through gated updates.
The short- and long-term states are $S_n\in\mathbb R^{K_s\times D}$ and $L_n\in\mathbb R^{K_l\times D}$, where $n$ indexes memory updates and $D$ is the memory VLM's hidden dimension.
We set $K_s=K_l=8$, giving 16 memory tokens in total.

\noindent\textbf{Multimodal context encoding.}
Unlike designs that compress new inputs before memory fusion, ReMe-Former uses stored states to guide encoding and compression as well as gated updates.
A pretrained VLM $E_\phi$ jointly interprets observations, instructions, executed controls, and memory, so retained experience shapes how current observations are understood and compressed.
Short-term updates read both previous states and long-term consolidation reads the updated short-term and previous long-term states.
We denote these input contexts by $X^s$ and $X^l$, respectively.

\noindent\textbf{Query-based memory compression.}
To maintain a short, fixed-length memory context, we use a fixed number of learned queries to compress the encoder's hidden sequence into candidate memory tokens.
Separate query banks $Q_s$ and $Q_l$ give the short- and long-term states distinct compression readouts through a shared two-layer Q-Former~\cite{li2023blip2}:
\begin{equation}
    \begin{aligned}
        H^b &= E_\phi(X^b),\\
        C^b &= \mathcal Q_\omega(H^b;Q_b),\quad b\in\{s,l\}.
    \end{aligned}
    \label{eq:memory_compression}
\end{equation}
Here, $C^b$ denotes the candidate memory for bank $b$.
Within each attention block, self-attention contextualizes the query tokens, and cross-attention reads the encoded context.

\noindent\textbf{Gated update and memory feedback.}
A compressed candidate may omit historical cues needed by later subtasks.
To retain useful information while incorporating new evidence, we use low-rank GRU-style update operators $G_s$ and $G_l$ with independent parameters for the two memory banks.
Each operator learns how much of the previous state to carry forward and how much new content to write.
Its gates read the previous state $h$, the candidate $C$, and their difference $C-h$ to compare stored and incoming features.
The reset gate $r$ and update gate $z$ are computed as
\begin{equation}
    \begin{aligned}
        u &= \operatorname{GELU}(W_u\operatorname{LN}([h,C,C-h])+b_u),\\
        r &= \sigma(W_ru+b_r),\quad z=\sigma(W_zu+b_z).
    \end{aligned}
    \label{eq:memory_gates}
\end{equation}
Brackets denote concatenation along the hidden dimension.
The reset gate $r$ modulates $h$ during residual refinement of $C$, while the update gate $z$ blends the refined candidate with $h$:
\begin{equation}
    \begin{aligned}
        u_c &= \operatorname{GELU}(W_i\operatorname{LN}([r\odot h,C])+b_i),\\
        \widetilde C &= C+W_ou_c+b_o,\\
        h' &= (1-z)\odot h+z\odot\widetilde C.
    \end{aligned}
    \label{eq:gated_blend}
\end{equation}
To limit parameter cost, we share gate parameters across slots within each bank and use low-dimensional bottlenecks in both branches, with $r$ and $z$ applied elementwise.
The updated states then feed back into the encoder, allowing subsequent compression to use the retained history.

\subsection{Dual-timescale recurrent memory}
\label{sec:recurrent_memory}

To track rapid scene changes while retaining earlier task cues across subtasks, ReMe-Former separates frequent short-term updates from less frequent long-term consolidation.

\noindent\textbf{Short-term updates.}
Short-term memory tracks recent scene and action changes by incorporating the incoming context $x_n$, which contains new images, completed controls, and instruction conditioning.
After initialization, we concatenate $x_n$, $L_{n-1}$, and $S_{n-1}$ along the token dimension.
Encoding and compressing this context with $Q_s$ yields candidate $C_n^s$, which updates the short-term state:
\begin{equation}
    S_n=G_s(S_{n-1},C_n^s).
    \label{eq:short_update}
\end{equation}
The previous short-term state carries recent information, while the long-term state supplies context from earlier task stages, helping interpret new evidence in relation to the ongoing task.

\noindent\textbf{Long-term consolidation.}
Long-term memory has a distinct update path in addition to its slower update rate.
It recursively integrates the already compressed short-term state while retaining earlier long-term information, forming a hierarchical flow from recent experience to persistent task history.
Every $P$ short-term updates, we encode $S_n$ with $L_{n-1}$ and compress their context using $Q_l$ to obtain candidate $C_n^l$.
The state updates as
\begin{equation}
    L_n=
    \begin{cases}
        G_l(L_{n-1},C_n^l), & n\bmod P=0,\\
        L_{n-1}, & \text{otherwise}.
    \end{cases}
    \label{eq:long_update}
\end{equation}
Between consolidation steps, long-term memory remains unchanged and provides context for subsequent short-term encoding.

\noindent\textbf{Initialization and persistence.}
At initialization, we compress the first observation into short-term memory and use it to update a zero-initialized long-term state.
Both states persist throughout an instruction, allowing retained history to support later subtasks, and reset at the start of a new full-instruction window.

\begin{figure}[t]
    \centering
    \includegraphics[width=\columnwidth]{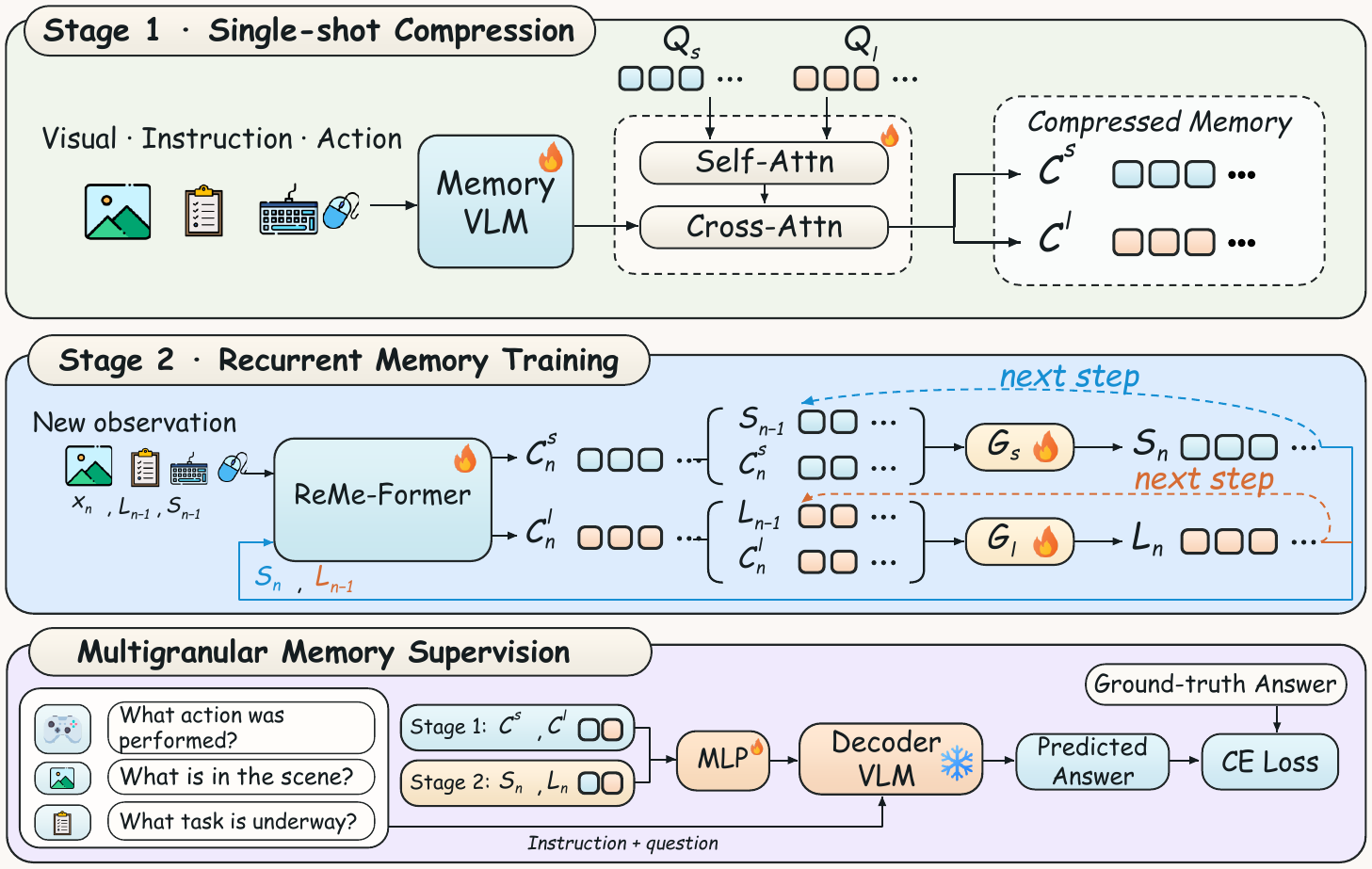}
    \caption{Two-stage ReMe-Former training. Stage~1 learns single-shot compression, and Stage~2 learns gated recurrent updates. Both stages are supervised by multigranular history QA through a frozen VLM decoder.}
    \label{fig:memory_supervision}
\end{figure}

\subsection{Multigranular memory learning}
\label{sec:memory_learning}

Instead of compressing history with external rules or learning memory indirectly through action supervision, we construct a large collection of multigranular history QA pairs to pretrain ReMe-Former before action-policy learning.
This supervision directly teaches ReMe-Former to retain, compress, and update task-relevant history.
As shown in \cref{fig:memory_supervision}, during training, a frozen VLM decoder takes the projected memory tokens, task instruction, and a history question as input and predicts the corresponding answer.
Further details are provided in Appendices~\ref{sec:appendix_supervision_construction} and~\ref{sec:appendix_memory_training}.

\noindent\textbf{Supervision construction.}
We construct history QA data from 980\,h of gameplay spanning 11 games.
To supervise immediate behavior and scene changes, recent experiences and routes, and longer-term task history, we construct descriptions and QA over history windows of varying durations.
Using video frames, annotated actions, and instructions, we prompt a teacher VLM to annotate individual events and organize them into a timeline.
For each history window, the teacher uses the corresponding frames and events to generate QA pairs covering player experiences, movement routes, scene descriptions, and task progress, along with additional QA pairs based on task-related questions it devises.
To improve general memory capabilities, we additionally annotate history QA pairs from 200\,h of Ego4D~\cite{grauman2022ego4d} videos.

\noindent\textbf{Two-stage memory training.}
Because recursive updates take the previous memory state as input, training from scratch may suffer from instability and poor convergence.
We therefore train ReMe-Former in two stages.
Both stages minimize teacher-forced answer cross-entropy, with questions and answers supplied only to the frozen decoder.
Stage~1 learns single-shot compression and readout from history windows.
We optimize LoRA~\cite{hu2022lora} parameters in the memory VLM's language module alongside the query banks, shared attention layers, and reading adapter, freezing the original language weights and vision encoder.
Stage~2 initializes from Stage~1 and trains the same modules and both gates through full-instruction streaming rollouts, reading previous states at each update and applying QA loss at selected anchors.
To bound activation memory, dual-clock truncated backpropagation through time (TBPTT) detaches short-term states every four updates and both states every four long-term writes, preserving forward values.

\subsection{VLA training and inference}
\label{sec:vla_learning}

\noindent\textbf{Memory-conditioned policy.}
To use retained history for action generation, we project short- and long-term memory tokens into the Policy VLM's embedding space through the reading adapter $P_\eta$.
The policy combines these tokens with the current image and task instruction to autoregressively generate keyboard-and-mouse controls.
We keep ReMe-Former frozen during action fine-tuning and optimize the policy's language parameters and reading adapter.

\noindent\textbf{Action supervised fine-tuning.}
To strengthen long-horizon planning and associate controls with task intent, we introduce Lookahead Action with Suffix Reasoning (LASR).
During training, the policy first predicts a 1\,s action sequence $\mathbf A_t$, then a reasoning suffix $c_t$ describing the current subtask and action intent.
We optimize a weighted sum of action and suffix cross-entropy, each averaged over its valid tokens.
Repeated controls are downweighted in the action loss to emphasize control changes.
We also include memory QA during fine-tuning to supervise the policy and adapter in reading stored history.

\noindent\textbf{Inference and asynchronous scheduling.}
At inference, the policy generates only a 250\,ms action chunk and skips the reasoning suffix to control latency.
It reads the latest committed memory while ReMe-Former processes incoming observations and completed controls.
Updated states are committed for subsequent decisions, allowing action generation to proceed without waiting for the current memory update.
Implementation details of memory readout, loss weighting, and control dispatch are provided in Appendices~\ref{sec:appendix_memory_architecture} and~\ref{sec:appendix_vla_training}.

\section{Experiments}
\label{sec:experiments}

\subsection{Experimental setup}
\label{sec:experimental_setup}

\begin{table*}[!t]
    \centering
    \caption{\textbf{Minecraft evaluation on MCU and MineDojo-300.} Left: MCU average success rates (ASR, \%). The ASR Mini and ASR All average 10 and 5 runs per task, respectively. Middle: MineDojo-300 success rates (\%). The rightmost column reports average latency (s, lower is better). Bold marks the best reported means among listed methods; ``--'' denotes unavailable results.}
    \label{tab:mcu_results}
    \begingroup
    \footnotesize
    \setlength{\tabcolsep}{2pt}
    \renewcommand{\arraystretch}{1.1}
    \newcommand{\mcusr}[2]{\ensuremath{#1^{\pm #2}}}
    \newcommand{\mcubestsr}[2]{\ensuremath{\mathbf{#1}^{\pm #2}}}
    \definecolor{mcuBlue}{HTML}{D2E6F7}
    \definecolor{mcuBlueLight}{HTML}{F0F6FC}
    \definecolor{mcuBlueAvg}{HTML}{E4F1FC}
    \definecolor{mcuGreen}{HTML}{E5F2D9}
    \definecolor{mcuGreenLight}{HTML}{F0F7E9}
    \definecolor{mcuGray}{HTML}{F6F6F6}
    \definecolor{mcuPurple}{HTML}{EDE3F4}
    \newcommand{\mcuheadergap}{\dimexpr\aboverulesep+\belowrulesep+\cmidrulewidth\relax}
    \newlength{\mcuspanwidth}
    \newcommand{\mcuspanfill}[4]{%
        \settowidth{\mcuspanwidth}{#4}%
        \smash{\rlap{\hspace*{-\tabcolsep}\textcolor{#2}{%
            \rule[-\dp\csname @arstrutbox\endcsname]%
                {\dimexpr\mcuspanwidth+2\tabcolsep\relax}%
                {\dimexpr#1\ht\csname @arstrutbox\endcsname
                    +#1\dp\csname @arstrutbox\endcsname+#3\relax}}}}%
    }
        \begin{tabular*}{\textwidth}{@{\extracolsep{\fill}}l*{6}{c}
            *{2}{>{\columncolor{mcuBlueAvg}}c}|
            *{2}{c}>{\columncolor{mcuGreenLight}}c|
            >{\columncolor{mcuGray}}c@{}}
            \toprule
                  & \multicolumn{8}{c|}{\cellcolor{mcuBlue}\textbf{MCU}}
                  & \multicolumn{3}{c|}{\cellcolor{mcuGreen}\textbf{MineDojo-300}}
                  & \\
            \cmidrule(lr){2-9}\cmidrule(l){10-12}
                & \multicolumn{2}{c}{\cellcolor{mcuBlueLight}Embodied}
                & \multicolumn{2}{c}{\cellcolor{mcuBlueLight}Combat}
                & \multicolumn{2}{c}{\cellcolor{mcuBlueLight}GUI}
                & \multicolumn{2}{c|}{\cellcolor{mcuBlue}Avg}
                & \cellcolor{mcuGray} & \cellcolor{mcuGray}
                & \cellcolor{mcuGreen} & \\
            \cmidrule(lr){2-3}\cmidrule(lr){4-5}\cmidrule(lr){6-7}\cmidrule(lr){8-9}
            \multirow{-3}{*}[\mcuheadergap]{Model}
                & Mini & All & Mini & All & Mini & All & Mini & All
                & \cellcolor{mcuGray}\mcuspanfill{2}{mcuGray}{\mcuheadergap}{Combat}%
                    \multirow{-2}{*}[0.5\mcuheadergap]{Combat}
                & \cellcolor{mcuGray}\mcuspanfill{2}{mcuGray}{\mcuheadergap}{Harvest}%
                    \multirow{-2}{*}[0.5\mcuheadergap]{Harvest}
                & \cellcolor{mcuGreen}\mcuspanfill{2}{mcuGreen}{\mcuheadergap}{Overall}%
                    \multirow{-2}{*}[0.5\mcuheadergap]{Overall}
                & \mcuspanfill{3}{mcuGray}{2\mcuheadergap}{\shortstack{Avg. latency\\(s) $\downarrow$}}%
                    \multirow{-3}{*}[\mcuheadergap]{\shortstack{Avg. latency\\(s) $\downarrow$}} \\
            \midrule
            \rowcolor{mcuBlueLight}
            \multicolumn{13}{l}{\textit{Game Control Policies}} \\
            VPT~\cite{baker2022vpt}
                & \mcusr{10.1}{3.6} & \mcusr{6.0}{11.4} & \mcusr{3.6}{7.7} & \mcusr{3.6}{7.7} & \mcusr{0.7}{0.1} & \mcusr{0.8}{3.3} & 4.8 & 3.5
                & -- & -- & -- & -- \\
            STEVE-1~\cite{lifshitz2023steve1}
                & \mcusr{8.4}{3.0} & \mcusr{8.0}{17.0} & \mcusr{4.9}{1.8} & \mcusr{3.9}{12.0} & 0.0 & \mcusr{3.2}{8.4} & 4.4 & 5.0
                & -- & -- & -- & -- \\
            ROCKET-1~\cite{cai2025rocket1}
                & \mcusr{19.2}{6.1} & \mcusr{18.9}{24.3} & \mcusr{29.8}{9.0} & \mcusr{27.9}{29.3} & 0.0 & 0.0 & 16.3 & 15.6
                & -- & -- & -- & -- \\
            JARVIS-VLA~\cite{li2025jarvisvla}
                & \mcusr{31.0}{12.7} & \mcusr{30.0}{35.4} & \mcusr{18.3}{5.2} & \mcusr{18.5}{22.7} & \mcusr{25.3}{5.7} & \mcusr{25.1}{23.9} & 24.9 & 24.5
                & 7.56 & 5.00 & 6.71 & 0.18 \\
            \midrule
            \rowcolor{mcuBlueLight}
            \multicolumn{13}{l}{\textit{VLM-Based Agents}} \\
            OpenHA~\cite{wang2025openha}
                & \mcusr{37.0}{15.9} & \mcusr{30.1}{13.9} & \mcusr{40.0}{19.6} & \mcusr{31.9}{13.7} & \mcusr{33.3}{13.3} & \mcusr{32.5}{9.2} & 36.8 & 31.5
                & -- & -- & -- & -- \\
            Game-TARS~\cite{wang2025gametars}
                & -- & \mcusr{50.4}{20.7} & -- & \mcusr{38.1}{24.6} & -- & \mcusr{39.1}{27.5} & -- & 42.5
                & -- & -- & -- & -- \\
            3A-VLA~\cite{zhou2026mainvla}
                & \mcusr{38.5}{11.8} & \mcusr{32.8}{15.4} & \mcusr{49.3}{13.5} & \mcusr{39.2}{16.2} & \mcusr{36.7}{8.1} & \mcusr{34.4}{14.4} & 41.5 & 35.5
                & -- & -- & -- & 0.30 \\
            \midrule
            \rowcolor{mcuBlueLight}
            \multicolumn{13}{l}{\textit{World Action Models}} \\
            GameWAM~\cite{guo2026gamewam}
                & \mcusr{70.0}{32.2} & \mcusr{47.5}{36.0} & \mcusr{39.0}{25.9} & \mcusr{32.2}{30.2} & \mcusr{43.0}{32.9} & \mcubestsr{60.0}{38.6} & 50.7 & 46.6
                & 14.00 & 9.88 & 12.63 & 0.64 \\
            \midrule
            \rowcolor{mcuBlueLight}
            \multicolumn{13}{l}{\textit{General-Purpose Foundation Models}} \\
            GPT-5.6 Sol~\cite{openai2026gpt56}
                & \mcusr{54.0}{19.0} & \mcusr{42.4}{14.9} & \mcusr{24.0}{18.9} & \mcusr{25.8}{14.7} & \mcusr{20.0}{16.3} & \mcusr{19.6}{18.6} & 32.7 & 29.3
                & 20.7 & 14.3 & 18.6 & 2.73 \\
            DeepSeek-V4.1-Flash~\cite{deepseek2026v41flash}
                & \mcusr{53.0}{28.9} & \mcusr{54.6}{27.0} & \mcusr{22.0}{17.2} & \mcusr{17.9}{14.1} & \mcusr{4.0}{3.6} & \mcusr{9.2}{5.4} & 26.3 & 27.2
                & 21.2 & 2.0 & 14.8 & 3.22 \\
            Qwen3.8-27B~\cite{qwen2026qwen38}
                & \mcusr{58.0}{30.3} & \mcusr{35.8}{24.3} & \mcusr{11.0}{8.7} & \mcusr{8.3}{10.4} & \mcusr{1.0}{0.8} & \mcusr{2.1}{3.2} & 23.3 & 15.4
                & 6.2 & 9.0 & 7.1 & 1.18 \\
            \midrule
            Qwen3.5-4B-SFT~\cite{qwen3.5}
                & \mcusr{68.0}{16.2} & \mcusr{54.9}{18.9} & \mcusr{52.0}{19.5} & \mcusr{53.8}{14.6} & \mcusr{44.0}{18.4} & \mcusr{48.8}{19.7} & 54.7 & 52.5
            & 43.5 & 18.0 & 35.0 & 0.26 \\
            \rowcolor{mcuPurple}
            \textbf{PRISM (Ours)}
                & \mcubestsr{73.0}{17.7} & \mcubestsr{61.8}{15.2} & \mcubestsr{63.0}{18.9} & \mcubestsr{60.7}{14.0} & \mcubestsr{46.0}{21.1} & \mcusr{54.6}{19.3}
                & \cellcolor{mcuBlue}\textbf{60.7} & \cellcolor{mcuBlue}\textbf{59.0}
                & \textbf{55.2} & \textbf{23.3} & \cellcolor{mcuGreen}\textbf{44.5} & \textbf{0.18} \\
            \bottomrule
        \end{tabular*}
    \endgroup
\end{table*}

\begin{table*}[!t]
    \centering
    \caption{\textbf{In-domain evaluation on Peacekeeper Elite and CS:GO.} Task success rates (\%) across short- and long-horizon tasks. Navigation difficulty increases with subtask count. Bold marks the best score in each column.}
    \label{tab:fps_benchmark}
    \begingroup
    \footnotesize
    \setlength{\tabcolsep}{2pt}
    \renewcommand{\arraystretch}{1.15}
    \begin{tabular*}{\textwidth}{@{\extracolsep{\fill}}l*{5}{c}|*{5}{c}@{}}
        \toprule
        Model & \multicolumn{5}{c|}{\textbf{Peacekeeper Elite}}
              & \multicolumn{5}{c}{\textbf{CS:GO}} \\
        \cmidrule(lr){2-6}\cmidrule(l){7-11}
            & \multicolumn{2}{c}{Short-horizon} & \multicolumn{3}{c|}{Long-horizon Navigation}
            & \multicolumn{2}{c}{Short-horizon} & \multicolumn{3}{c}{Long-horizon Navigation} \\
        \cmidrule(lr){2-3}\cmidrule(lr){4-6}\cmidrule(lr){7-8}\cmidrule(l){9-11}
            & Combat & Interaction & Easy & Medium & Hard
            & Combat & Interaction & Easy & Medium & Hard \\
        \midrule
        GPT-5.6 Sol~\cite{openai2026gpt56}
            & 44.0 & 64.0 & 50.0 & 40.0 & 15.0
            & 33.3 & 46.7 & 36.7 & 13.3 & 6.7 \\
        DeepSeek-V4.1-Flash~\cite{deepseek2026v41flash}
            & 20.0 & 24.0 & 13.3 & 15.0 & 10.0
            & 20.0 & 30.0 & 23.3 & 6.7 & 3.3 \\
        Qwen3.8-27B~\cite{qwen2026qwen38}
            & 16.0 & 32.0 & 20.0 & 10.0 & 10.0
            & 23.3 & 16.7 & 10.0 & 3.3 & 0.0 \\
        3A-VLA~\cite{zhou2026mainvla}
            & 68.0 & 64.0 & 40.0 & 40.0 & 25.0
            & 60.0 & 53.3 & 43.3 & 23.3 & 6.7 \\
        \midrule
        Qwen3.5-4B-SFT~\cite{qwen3.5}
            & 72.0 & 68.0 & 43.3 & 30.0 & 20.0
            & 71.6 & 53.3 & 40.0 & 26.7 & 10.0 \\
        \textbf{PRISM (Ours)}
            & \textbf{76.0} & \textbf{80.0} & \textbf{60.0} & \textbf{55.0} & \textbf{35.0}
            & \textbf{73.3} & \textbf{56.7} & \textbf{53.3} & \textbf{36.7} & \textbf{20.0} \\
        \bottomrule
    \end{tabular*}
    \endgroup
\end{table*}

\noindent\textbf{Benchmarks and metrics.}
We evaluate PRISM across multiple games and task settings.
For Minecraft, we use MCU~\cite{zheng2025mcu} and MineDojo-300~\cite{ouyang2026player1}.
MCU provides composable atomic tasks that primarily assess short-horizon control; we group these tasks into embodied, combat, and GUI categories for evaluation.
MineDojo-300 includes longer tasks and consists of 300 tasks selected from MineDojo, with 200 combat and 100 resource-harvesting tasks.
For in-domain evaluation, we construct short- and long-horizon tasks in Peacekeeper Elite and CS:GO.
Short-horizon tasks cover combat and interaction, while long-horizon navigation tasks require the agent to complete multiple subtasks.
All Minecraft and in-domain test scenes are held out from training to ensure fair comparisons.
To assess \mbox{out-of-domain (OOD)} generalization, we evaluate on ViZDoom-10~\cite{kempka2016vizdoom}, which comprises ten maps grouped into precision shooting, goal navigation, mobile combat, and survival.
We normalize ViZDoom-10 returns by map-specific scales and average over 50 fixed seeds per map, then across maps within each category and overall.
We also report closed-loop task performance on three additional unseen games in Appendix~\ref{sec:appendix_unseen_games}.
Further evaluation protocols are detailed in Appendix~\ref{sec:appendix_evaluation_protocols}.

\noindent\textbf{Baselines.}
For Minecraft and OOD evaluation, we compare PRISM with a range of game control models and general-purpose foundation models.
For fair in-domain comparisons, we include general-purpose foundation models and 3A-VLA~\cite{zhou2026mainvla} trained on the corresponding games.
All general-purpose foundation models use the same prompts as PRISM.
Qwen3.5-4B-SFT replaces the memory module with a four-frame sliding window and uses the same training data and procedure as PRISM.

\noindent\textbf{Implementation details.}
We initialize both the memory VLM and Policy VLM from Qwen3.5-4B~\cite{qwen3.5}.
We fine-tune the action policy on gameplay demonstrations from AceAction-5M~\cite{li2026aceaction}, using approximately 878\,h of data from Minecraft, Peacekeeper Elite, CS2, and CS:GO.
The fine-tuning mixture also includes auxiliary data from Minecraft-VLP~\cite{li2025jarvisvla} and GameQA~\cite{tong2026gamerl}.
Together, these auxiliary data account for 5\% of the mixture, while samples from Stage~2 memory training account for a further 5\%.
We use an input image resolution of $640\times360$ pixels and train PRISM on 16~H20~GPUs.
Further training and inference settings are provided in Appendices~\ref{sec:appendix_training_settings} and~\ref{sec:appendix_inference_latency}.

\subsection{Main results}
\label{sec:main_results}

We compare closed-loop control across Minecraft benchmarks, in-domain games, and ViZDoom-10 to assess instruction following across task horizons and game environments.

\noindent\textbf{Performance on Minecraft benchmarks.}
As reported in \cref{tab:mcu_results}, PRISM achieves the highest average success rates on MCU Mini and All, exceeding GameWAM by 10.0 and 12.4 percentage points, respectively.
Its advantage over the strongest baseline widens on MineDojo-300's longer tasks: PRISM reaches 44.5\% overall success, 25.9 percentage points above GPT-5.6 Sol.
This wider margin supports retaining task-relevant history beyond the recent observation window.
PRISM also maintains an average latency of 0.18\,s versus 0.64\,s for GameWAM, combining stronger long-horizon execution with responsive real-time control.

\noindent\textbf{Other In-domain games.}
Beyond Minecraft, \cref{tab:fps_benchmark} shows that PRISM outperforms both general-purpose models and 3A-VLA in combat, interaction, and navigation across Peacekeeper Elite and CS:GO.
The lead persists at every navigation difficulty as the number of subtasks increases, consistent with the role of persistent task context in carrying progress into subsequent decisions.
For example, on hard CS:GO navigation tasks, PRISM achieves 20.0\% success compared with 6.7\% for 3A-VLA.

\noindent\textbf{Out-of-domain games.}
ViZDoom-10 evaluates transfer to a game outside any training data.
As shown in \cref{tab:ood_results}, PRISM achieves the highest overall mean scaled return and leads in precision shooting, goal navigation, and survival.
The largest relative gain over the strongest baseline in each category occurs in goal navigation, where memory-dependent long-horizon decisions require retaining earlier observations and spatial context.

\begin{table}[!t]
    \centering
    \caption{\textbf{OOD evaluation on ViZDoom-10.} Mean scaled returns (higher is better) over 50 trials per map.}
    \label{tab:ood_results}
    \begingroup
    \footnotesize
    \setlength{\tabcolsep}{1pt}
    \renewcommand{\arraystretch}{1.15}
    \begin{tabular*}{\columnwidth}{@{\extracolsep{\fill}}l*{4}{c}|c@{}}
        \toprule
        \multirow{2}{*}{Model} & Precision & Goal & Mobile
            & \multirow{2}{*}{Survival} & \multirow{2}{*}{Overall} \\
            & shooting & navigation & combat & & \\
        \midrule
        JARVIS-VLA~\cite{li2025jarvisvla} & $-0.6270$ & $-0.1459$ & 0.1340 & 0.1565 & $-0.1458$ \\
        NitroGen~\cite{magne2026nitrogen} & $-0.3877$ & $-0.0732$ & 0.0740 & 0.1471 & $-0.0793$ \\
        Open-P2P-1.2B~\cite{yue2026openp2p} & $-0.5385$ & $-0.0174$ & 0.6493 & 0.1525 & 0.0602 \\
        GameWAM~\cite{guo2026gamewam} & 0.1175 & $-0.1285$ & \textbf{1.1860} & 0.1424 & 0.3938 \\
        GPT-5.6 Sol~\cite{openai2026gpt56} & 0.7967 & 0.2381 & 0.1533 & 0.5882 & 0.4503 \\
        DeepSeek-V4.1-Flash~\cite{deepseek2026v41flash} & 0.6310 & 0.1237 & 0.1867 & 0.5059 & 0.3712 \\
        Qwen3.8-27B~\cite{qwen2026qwen38} & 0.4660 & $-0.0206$ & 0.5133 & 0.5415 & 0.3980 \\
        \midrule
        \textbf{PRISM (Ours)} & \textbf{1.0337} & \textbf{0.4547} & 0.5567 & \textbf{0.6132} & \textbf{0.6907} \\
        \bottomrule
    \end{tabular*}
    \endgroup
\end{table}

\subsection{Memory analysis}
\label{sec:memory_analysis}

\begin{figure}[!t]
    \centering
    \input{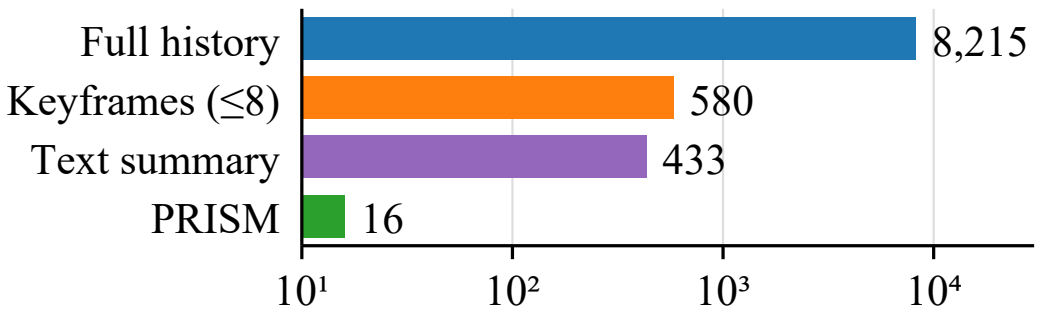}
    \caption{\textbf{Memory QA accuracy and context cost.} (a) Accuracy (\%) on 500 held-out AceAction-5M samples. (b) Average history tokens.}
    \label{fig:memory_qa_results}
\end{figure}

\noindent\textbf{Memory question answering.}
To assess whether compressed memory retains task-relevant history, we use 500 QA samples about short- and long-term history from held-out AceAction-5M gameplay videos and associated action sequences~\cite{li2026aceaction}.
Full history supplies the historical frames directly, keyframe memory selects up to eight frames, and PRISM compresses the same history into recursively updated memory tokens.
Text summary memory summarizes historical frames in 2\,s segments and stores the resulting text.
The same frozen Qwen3.5-4B decoder answers each question separately using each history representation.
As shown in \cref{fig:memory_qa_results}, PRISM outperforms keyframe memory across all four question categories and even surpasses full history on task progress and task-related facts.
These gains indicate that ReMe-Former learns to selectively retain key task information.
Text summaries also underperform PRISM across all four categories despite using an average of 433 history tokens.
Although full history preserves more experiential and spatial detail, its accumulation of thousands of visual tokens increases inference cost and limits its use in real-time game control.
With only 16 memory tokens, PRISM balances task-relevant information retention with a compact context.

\begin{figure*}[!t]
    \centering
    \includegraphics[width=\textwidth]{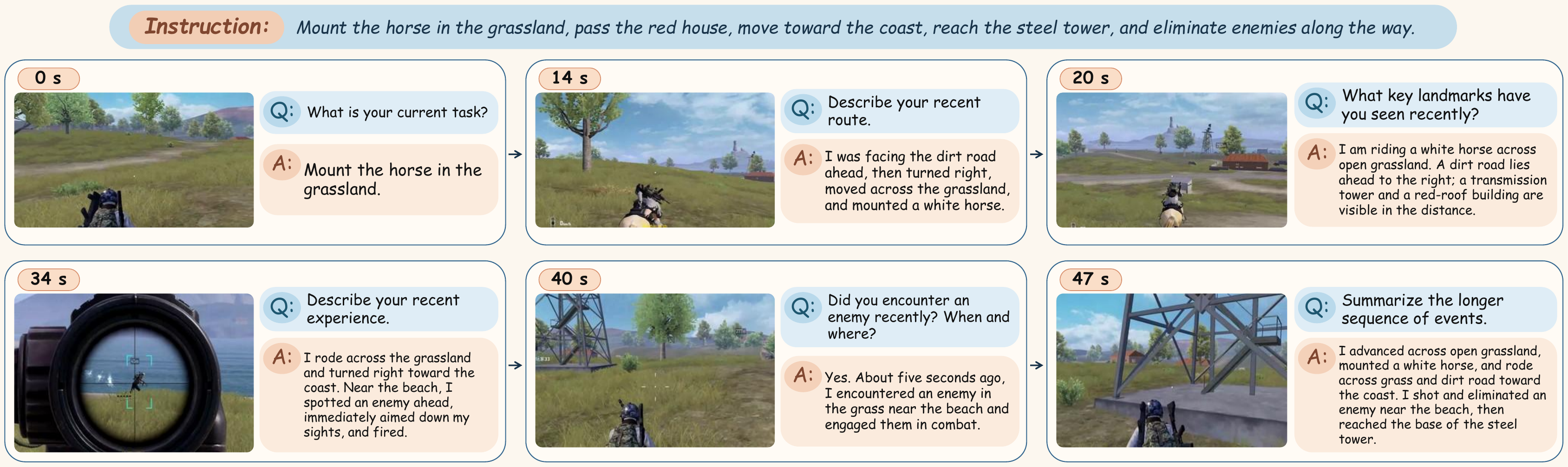}
    \caption{\textbf{Memory probing along a gameplay trajectory.}}
    \label{fig:memory_case_study}
\end{figure*}

\subsection{Ablation studies}
\label{sec:ablation_studies}

\noindent\textbf{Memory representations.}
For a fair comparison, all variants use the same backbone and are trained on the same data with LASR.
The single-frame baseline uses only the current image; sliding windows retain recent frames and discard older observations.
Text summary memory combines a two-frame sliding window with brief descriptions of video segments outside that window.
Keyframe memory uses cosine similarity between visual features to filter redundant frames and retain a sparse buffer.
For learned memory baselines, we adapt $\mu$VLA~\cite{cherepanov2026muvla} to carry memory tokens between policy steps and update them through backbone self-attention, and HAMLET~\cite{koo2026hamlet} to summarize each timestep with moment tokens and aggregate these summaries across time.
Implementation details are given in Appendix~\ref{sec:appendix_history_baselines}.

As shown in \cref{tab:memory_representation_ablations}, sliding windows improve on single-frame input, but extending the window to eight frames increases token cost and lowers success.
Their finite span still makes earlier task cues unavailable once those cues leave the window.
Text summaries improve multistep harvesting over the two-frame window but yield little combat gain, consistent with retaining task progress while losing fine spatiotemporal evidence during verbalization.
Keyframe selection improves combat but not harvesting over single-frame input, suggesting that filtering visual redundancy can omit evidence linking successive subtasks.
Recurrent memory ($\mu$VLA) improves both categories, although its larger state still trails PRISM.
HAMLET's compact timestep aggregation benefits only combat, indicating that token reduction alone does not ensure effective retention across task types.
PRISM leads in both categories, reaching 44.5\% overall success with 16 tokens.
Its dedicated memory VLM uses stored states to guide the encoding and compression of new observations and executed controls, while gated updates recursively consolidate short-term states into long-term memory.
Trained with history QA, this hierarchy retains events and task progress as compact abstractions, supporting control beyond the recent observation window.

\begin{table}[!t]
    \centering
    \caption{\textbf{Memory representation comparison on MineDojo-300.} All variants use the same instruction-action training data. Average history token counts exclude the current image frame, system prompt, and task instruction.}
    \label{tab:memory_representation_ablations}
    \begingroup
    \footnotesize
    \setlength{\tabcolsep}{2pt}
    \renewcommand{\arraystretch}{1.15}
    \begin{tabular*}{\columnwidth}{@{\extracolsep{\fill}}l*{4}{c}@{}}
        \toprule
        History input & Combat & Harvest & Overall & Hist. tokens $\downarrow$ \\
        \midrule
        Single frame(no memory)                 & 38.5 & 12.0 & 29.7 & \textbf{0} \\
        Sliding window (2 frames)    & 44.0 & 16.0 & 34.7 & 215 \\
        Sliding window (4 frames)    & 43.5 & 18.0 & 35.0 & 630 \\
        Sliding window (8 frames)    & 39.5 & 14.0 & 31.0 & 1,396 \\
        Text summary memory         & 44.5 & 22.0 & 37.0 & 433 \\
        Recurrent memory ($\mu$VLA)~\cite{cherepanov2026muvla} & 42.0 & 21.0 & 35.0 & 64 \\
        Latent tokens (HAMLET)~\cite{koo2026hamlet} & 41.5 & 11.0 & 31.3 & 4 \\
        Keyframes ($\leq 8$ frames)  & 45.5 & 11.0 & 34.0 & 387 \\
        \midrule
        \textbf{PRISM (Ours)}        & \textbf{55.2} & \textbf{23.3} & \textbf{44.5} & 16 \\
        \bottomrule
    \end{tabular*}
    \endgroup
\end{table}

\noindent\textbf{Component ablations.}
As shown in \cref{tab:component_ablations}, replacing gated fusion with direct candidate replacement lowers success in both categories, particularly harvesting, supporting selective retention during successive updates.
Removing either short- or long-term memory tokens also reduces success, with a larger decline when short-term tokens are removed.
This pattern highlights the importance of recent scene detail, while the gains from long-term tokens support retaining earlier events and task progress across subtasks.
Finally, removing LASR reduces overall success from 44.5\% to 30.3\%, indicating the benefit of jointly supervising extended action sequences and a reasoning suffix that explains subtask intent.

\begin{table}[!t]
    \centering
    \caption{\textbf{Component ablations on MineDojo-300.} Ablated variants use 200 combat and 100 harvesting evaluations. Overall pools successes across both categories.}
    \label{tab:component_ablations}
    \begingroup
    \footnotesize
    \setlength{\tabcolsep}{2pt}
    \renewcommand{\arraystretch}{1.15}
    \begin{tabular*}{\columnwidth}{@{\extracolsep{\fill}}l*{3}{c}@{}}
        \toprule
        Variant & Combat & Harvest & Overall \\
        \midrule
        \textbf{PRISM (Ours)}       & \textbf{55.2} & \textbf{23.3} & \textbf{44.5} \\
        w/o Gate                   & 53.5 & 14.0 & 40.3 \\
        w/o short-term memory tokens & 41.5 & 10.0 & 31.0 \\
        w/o long-term memory tokens  & 46.0 & 17.0 & 36.3 \\
        w/o memory                  & 38.5 & 12.0 & 29.7 \\
        w/o LASR                   & 40.0 & 11.0 & 30.3 \\
        \bottomrule
    \end{tabular*}
    \endgroup
\end{table}

\subsection{Qualitative analysis}
\label{sec:qualitative_analysis}

To further analyze what PRISM retains during gameplay, we probe its memory at successive points in a Peacekeeper Elite trajectory, as illustrated in \cref{fig:memory_case_study}.
At 20\,s, the response identifies route landmarks; at 40\,s, it recalls the earlier enemy encounter near the beach.
By 47\,s, the answer reconstructs horse mounting, coastal navigation, combat, and arrival at the tower in temporal order.
These responses illustrate how the compact memory retains recent scene details alongside an ordered history of task progress, consistent with the dual-timescale design.

\FloatBarrier
\section{Conclusions}
\label{sec:conclusions}

We present PRISM, a memory-augmented VLA framework for real-time game control.
Trained in two stages with multigranular history QA, ReMe-Former learns task-conditioned compression and gated recurrent updates at two timescales to retain recent details and earlier task progress.
Memory updates run asynchronously with action generation.
Experiments across in-domain and unseen games show improved overall control, while memory QA and ablations support task-relevant retention within a fixed context budget.

\ifdefined\prismarxiv\else\clearpage\fi
\section*{LLM Usage Statement}

We used Qwen3.8-27B and GLM 5.3 Flash to generate dataset annotations, including event timelines, experience summaries, and history question-answer pairs.
These annotations provide supervision for task-relevant history retention and recurrent memory updates.
GPT-based tools, including OpenAI Codex, assisted with language polishing and grammar correction, as well as manuscript drafting and revision.
The authors are responsible for the study design, experimental results, citations, and final manuscript.

{
    \small
    \bibliographystyle{ieeenat_fullname}
    \bibliography{main}
}

\clearpage
\ifdefined\prismarxiv\else\setcounter{page}{1}\fi
\maketitlesupplementary

\appendix
\setcounter{equation}{0}
\renewcommand{\theequation}{A\arabic{equation}}
\renewcommand{\theHequation}{appendix.\arabic{equation}}

\section{Implementation and training details}
\label{sec:appendix_method}

\subsection{Memory architecture and readout}
\label{sec:appendix_memory_architecture}

\noindent\textbf{Architecture and memory clocks.}
\Cref{tab:appendix_memory_config} summarizes the memory architecture and update schedules.
The short- and long-term banks use independent low-rank GRU-style cells with a bottleneck dimension of 256.
Both update gates are initialized to 0.8 and learn elementwise, input-dependent values during training.
States persist across subtasks and reset at full-instruction or game-episode boundaries.

\begin{table}[!ht]
    \centering
    \caption{\textbf{Memory architecture and update schedules.} The 16 implicit memory tokens exclude boundary markers. TBPTT lengths count updates on each memory clock.}
    \label{tab:appendix_memory_config}
    \begingroup
    \footnotesize
    \setlength{\tabcolsep}{2pt}
    \renewcommand{\arraystretch}{1.15}
    \begin{tabular*}{\columnwidth}{@{\extracolsep{\fill}}lr@{}}
        \toprule
        Parameter & Value \\
        \midrule
        Memory-token dimension & 2,560 \\
        Short-term / long-term tokens & 8 / 8 \\
        Total memory tokens & 16 \\
        Query-based compression layers & 2 \\
        Compression hidden dimension & 1,024 \\
        Attention heads & 16 \\
        Feed-forward expansion & $4\times$ \\
        Adapter widths & $2560\to10240\to2560$ \\
        Adapter activation / norm. & GELU, LayerNorm \\
        GRU bottleneck dimension & 256 \\
        Initial update gate (both banks) & 0.8 \\
        Short-term update interval & 0.5\,s (2\,Hz) \\
        Long-term update interval & 16 short-term updates (8\,s) \\
        Short-term TBPTT length & 4 updates \\
        Long-term TBPTT length & 4 writes \\
        \bottomrule
    \end{tabular*}
    \endgroup
\end{table}

\noindent\textbf{Memory readout.}
The reading adapter projects each memory token $m$ independently into the downstream embedding space through a two-layer MLP:
\begin{equation}
    P_\eta(m)=\operatorname{LN}\!\left(W_2\operatorname{GELU}(W_1m+b_1)+b_2\right).
    \label{eq:memory_adapter}
\end{equation}
The first projection is followed by GELU, and the output projection is followed by layer normalization.

\subsection{Memory supervision construction}
\label{sec:appendix_supervision_construction}

We construct history QA from approximately 980\,h of gameplay spanning 11 games (Peacekeeper Elite, Valorant, Minecraft, CS:GO, CS2, Roblox: Eat the World, PUBG, Fortnite, Call of Duty, Left 4 Dead 2, and Slime Rancher).
\Cref{tab:appendix_gameplay_qa} summarizes gameplay history coverage and training QA counts by game.
We also annotate history QA from 200\,h of Ego4D~\cite{grauman2022ego4d} videos.

\begin{table}[!ht]
    \centering
    \caption{\textbf{Gameplay history QA data.} The table reports the duration of gameplay history covered by the QAs and the number of training QA pairs.}
    \label{tab:appendix_gameplay_qa}
    \footnotesize
    \setlength{\tabcolsep}{2pt}
    \renewcommand{\arraystretch}{1.15}
    \begin{tabular*}{\columnwidth}{@{\extracolsep{\fill}}lrr@{}}
        \toprule
        Game & History coverage (h) & Training QA pairs \\
        \midrule
        Minecraft & 206 & 4,362,903 \\
        Peacekeeper Elite & 283 & 6,581,175 \\
        CS:GO & 87 & 1,738,230 \\
        CS2 & 261 & 5,945,853 \\
        Roblox & 99 & 1,873,205 \\
        Other games & 45 & 864,261 \\
        \bottomrule
    \end{tabular*}
\end{table}

Timeline events cover enemy encounters, player behavior, and key objects.
Event records contain their category, time interval, behavior or location description, and the observation time assigned to each fact.
Key-object annotations prioritize instruction targets, interaction objects, and route landmarks.
The teacher uses images and available events from the corresponding historical window to generate visual-semantic answers.
SAM~3~\cite{carion2026sam3} generates object bounding-box annotations from the videos as additional training supervision.

Windows end at anchor $t$ and span the preceding 1, 8, or 64\,s.
The 1\,s targets describe immediate behavior and scene changes; 8\,s targets cover recent experiences, routes, location, encounters, and key objects; 64\,s targets summarize longer experiences, routes, and task cues.
Windows can cross subtask boundaries but stop at the full instruction's start, using the available duration when history is shorter.
These windows define the history covered by the answers.
Exact action-recall targets encode up to 4\,s of completed control logs.
Current-subtask and progress labels follow subtask timestamps and annotation order.

For instruction details, key events, and long-term task cues, generated QA records the associated instruction span, visual fact, and observation time.
We use GLM 5.3 Flash to automate semantic review and causal checks.
Semantic review checks task relevance, question specificity, visual support, and whether the answer requires visual evidence.
Current-subtask, progress, and instruction-related questions always include the full instruction.
For other question types, instruction inclusion is assigned to approximately 10\% of samples when building the dataset and remains fixed during training, with the same conditioning at the encoder and decoder.

Causal checks use source timestamps: visual QA uses evidence available by the anchor, and action recall uses completed control intervals.
Answers use the player's first-person perspective and express relative time with respect to the anchor.
Structural, evidence, and temporal validation removes unanswerable, out-of-window, unsupported, or conflicting samples.
Valid QA is deduplicated and combined across games.
We manually reviewed a sample of 300 QA pairs and found no apparent errors in 95.7\% of them.
\Cref{fig:appendix_history_qa_examples} shows short- and long-history QA samples from gameplay videos.
\Cref{fig:appendix_real_history_qa_examples} illustrates the same QA format on an egocentric kitchen video.

\subsection{Memory training}
\label{sec:appendix_memory_training}

\noindent\textbf{Memory QA objective.}
For $N$ QA samples, let $q_i$ and $y_i$ denote the question and answer, and let $M_i$ contain the short, long, or joint memory selected for that question.
The frozen QA decoder $D_0$ receives $Z_i=(P_\eta(M_i),g_i,q_i)$, where $g_i$ is the sample's instruction conditioning.
Under teacher forcing, the objective is
\begin{equation}
    \begin{aligned}
        \ell_i &=-\frac{1}{|y_i|}\sum_{j=1}^{|y_i|}
        \log p_{D_0}(y_{i,j}\mid Z_i,y_{i,<j}),\\
        \mathcal L_{\mathrm{mem}} &= \frac{1}{N}\sum_{i=1}^{N}\ell_i.
    \end{aligned}
    \label{eq:memory_loss}
\end{equation}
Here, $|y_i|$ counts valid answer tokens.
This normalization gives each QA sample equal weight after averaging its token losses.
Stage~2 applies the same objective to recurrent states at the corresponding QA anchors.

\noindent\textbf{Recurrent training protocol.}
Stage~2 completes each full-instruction window's rollout before updating parameters, and questions at the same QA anchor share a memory state.
We use dual-clock truncated backpropagation through time (TBPTT), partitioning the graph by short-term updates and long-term writes.
We detach short-term state every four updates and long-term state every four writes.
At each long-term truncation boundary, both states are detached to cut the cross-block path from old long-term memory through short-term memory to the new long-term state.
Detachment preserves forward state values while limiting the backward graph span.

\subsection{VLA training and execution}
\label{sec:appendix_vla_training}

\noindent\textbf{Action output format.}
The Policy VLM generates keyboard-and-mouse controls as structured text. Each 250\,ms block has the form
\[
    \texttt{X Y Z;g1;g2;g3;g4;g5}.
\]
The signed integers \texttt{X} and \texttt{Y} encode the total horizontal and vertical mouse displacement over the block, with positive values pointing right and down. Both values are clipped to $[-1000,1000]$.
One unit represents $0.15^\circ$ of camera rotation, or $0.1\%$ of the shorter side of the original game window when controlling a GUI cursor.
The integer \texttt{Z} encodes scroll-wheel ticks and is set to zero for games without scroll annotations.
Each \texttt{g} field lists the keys and mouse buttons held together for one 50\,ms interval, separated by spaces. An empty field denotes that all keys and buttons are released.
For example, \verb|10 -4 0;W;W;W LB;W LB;| holds \texttt{W} for 200\,ms, adds the left mouse button during the third and fourth intervals, and releases both for the final 50\,ms.

During LASR training, the action line joins four consecutive blocks with \texttt{\textbar} to cover the next 1\,s. A newline separates this line from the reasoning suffix enclosed in \verb|<think>| and \verb|</think>| tags.
At inference, the policy generates one 250\,ms block and skips the reasoning suffix.

\noindent\textbf{Action loss weighting.}
The action and suffix losses are normalized separately by their valid-token counts.
To address the temporal correlation between controls, we downweight repetitions of action component $c$ by $w_c=\gamma^{k_c-1}$, where $k_c$ is its consecutive repetition count and $\gamma$ is a decay factor.
The weighted action loss is divided by the original valid-token count rather than the sum of weights, increasing the relative contribution of control changes.

\noindent\textbf{Control execution and memory scheduling.}
The policy incrementally dispatches complete control units and replans from new observations.
Let $M_{t^-}=(S_{t^-},L_{t^-})$ denote the latest committed states before the current observation enters memory.
While ReMe-Former processes that observation and completed controls, the policy decodes actions from $M_{t^-}$.
New memory states become available to subsequent decisions after they are committed.

\subsection{Training data and optimization}
\label{sec:appendix_training_settings}

Both the memory VLM and Policy VLM are initialized from Qwen3.5-4B~\cite{qwen3.5}.
Action fine-tuning uses approximately 878\,h of AceAction-5M demonstrations~\cite{li2026aceaction} from Minecraft, Peacekeeper Elite, CS2, and CS:GO.
Auxiliary data comprise 258,395 Minecraft-VLP examples~\cite{li2025jarvisvla} and 60,757 GameQA examples~\cite{tong2026gamerl}, together accounting for 5\% of the fine-tuning mixture.
A further 5\% consists of Stage~2 memory-training samples.
PRISM processes images at $640\times360$ pixels, and training uses 16~H20~GPUs.

\noindent\textbf{Trainable modules and optimization.}
\Cref{tab:appendix_optimization} lists the settings for memory adaptation (Stages~1 and~2) and policy supervised fine-tuning (SFT).
Memory-encoder LoRA uses rank 16, alpha 32, scaling $\alpha/r=2$, and zero dropout.
During policy SFT, the policy-side reading adapter remains trainable while the pretrained memory module stays frozen.

\begin{table*}[!t]
    \centering
    \caption{\textbf{Optimization settings.} Memory adaptation covers Stages~1 and~2; policy SFT trains the action model with the memory module frozen. Batch sizes are global across all GPUs.}
    \label{tab:appendix_optimization}
    \begingroup
    \footnotesize
    \setlength{\tabcolsep}{4pt}
    \renewcommand{\arraystretch}{1.15}
    \begin{tabular*}{\textwidth}{@{\extracolsep{\fill}}>{\raggedright\arraybackslash}p{0.17\textwidth}>{\raggedright\arraybackslash}p{0.38\textwidth}>{\raggedright\arraybackslash}p{0.38\textwidth}@{}}
        \toprule
        Setting & Memory adaptation & Policy SFT \\
        \midrule
        Trainable modules & Encoder LoRA; shared attention layers; memory queries and special-token embeddings; GRU gates (Stage~2 only); reading adapter & Full policy language model and output head; policy-side reading adapter \\
        Frozen modules & Base language weights; vision encoder and merger; QA decoder & Policy vision encoder and merger; pretrained memory module \\
        Backbone learning rate & $2\times10^{-6}$ (LoRA) & $1\times10^{-5}$ (full language model) \\
        Memory / adapter learning rate & $1\times10^{-5}$ & $5\times10^{-5}$ (adapter) \\
        GPUs & 16 & 16 \\
        Global batch size & 16 instruction windows & 160 samples \\
        Optimizer & AdamW & AdamW with ZeRO-2 \\
        Adam parameters & $\beta=(0.9,0.999)$, $\epsilon=10^{-8}$ & $\beta=(0.9,0.999)$, $\epsilon=10^{-8}$ \\
        Weight decay & Regular memory weights and adapter: 0.01; LoRA, bias, and normalization parameters: 0 & Language model: 0.01; adapter: 0 \\
        Warm-up & 3\% of update steps & 3\% of update steps \\
        Learning-rate schedule & Cosine decay & Cosine decay \\
        Gradient clipping & Maximum norm 1.0 & Maximum norm 1.0 \\
        \bottomrule
    \end{tabular*}
    \endgroup
\end{table*}

\section{Evaluation protocols}
\label{sec:appendix_experimental_setup}

\subsection{Game benchmarks}
\label{sec:appendix_evaluation_protocols}

\noindent\textbf{Minecraft.}
We evaluate on MCU~\cite{zheng2025mcu} and MineDojo-300~\cite{ouyang2026player1}.
MCU results are grouped into embodied, combat, and GUI tasks; Mini and All success rates average 10 and 5 runs per task, respectively.
MineDojo-300 contains 200 combat and 100 resource-harvesting tasks.
We run each task three times and average the three success outcomes to obtain its success rate.
We average the per-task success rates within each category and across all 300 tasks for the overall score.

\noindent\textbf{In-domain games.}
Peacekeeper Elite and CS:GO are evaluated separately.
Short-horizon tasks cover combat and interaction.
Long-horizon navigation tasks are grouped by the number of subtasks: Easy contains 2--3, Medium contains 4--5, and Hard contains more than 5.
For Peacekeeper Elite, combat and interaction each use 50 evaluation samples; Easy, Medium, and Hard navigation use 60, 40, and 40 samples, respectively.
For CS:GO, each of the five categories uses 60 evaluation samples.
We report task success rates for each game, task category, and difficulty level.

\noindent\textbf{ViZDoom-10.}
We follow Player-1~\cite{ouyang2026player1} for map selection, reward settings, return scales, and episode budgets.
The ten maps cover precision shooting, goal navigation, mobile combat, and survival, as listed in \Cref{tab:appendix_vizdoom_settings}.
Each map is evaluated with the same 50 fixed seeds across models.
Each decision advances two simulator tics; an episode ends at its decision limit or an earlier native termination condition.
For each episode, we divide the raw cumulative return by the map-specific scale $c_m$, then average over the 50 seeds to obtain the map score.
Category scores average equally over their maps, and the overall score averages equally over all ten maps.
The four categories therefore contribute in proportion to their map counts, $3:2:3:2$.

\begin{table}[!ht]
    \centering
    \caption{\textbf{ViZDoom-10 evaluation settings.} Map groups, return scales, and maximum decisions per episode.}
    \label{tab:appendix_vizdoom_settings}
    \begingroup
    \footnotesize
    \setlength{\tabcolsep}{3pt}
    \renewcommand{\arraystretch}{1.1}
    \begin{tabular*}{\columnwidth}{@{\extracolsep{\fill}}lrr@{}}
        \toprule
        Map & Scale $c_m$ & Max. decisions \\
        \midrule
        \multicolumn{3}{@{}l}{\textit{Precision shooting}} \\
        Basic                    & 100   & 150 \\
        Defend the Center        & 10    & 1,050 \\
        Defend the Line          & 10    & 1,050 \\
        \addlinespace[2pt]
        \multicolumn{3}{@{}l}{\textit{Goal navigation}} \\
        Deadly Corridor          & 1,000 & 1,050 \\
        My Way Home              & 1     & 1,050 \\
        \addlinespace[2pt]
        \multicolumn{3}{@{}l}{\textit{Mobile combat}} \\
        Battle 1                 & 10    & 1,050 \\
        Battle 2                 & 10    & 1,050 \\
        Deathmatch               & 10    & 2,100 \\
        \addlinespace[2pt]
        \multicolumn{3}{@{}l}{\textit{Survival}} \\
        Health Gathering         & 2,100 & 1,050 \\
        Health Gathering Supreme & 2,100 & 1,050 \\
        \bottomrule
    \end{tabular*}
    \endgroup
\end{table}

\subsection{Baseline models and prompts}
\label{sec:appendix_baselines}

\begin{figure*}[!tp]
    \centering
    \includegraphics[width=\textwidth]{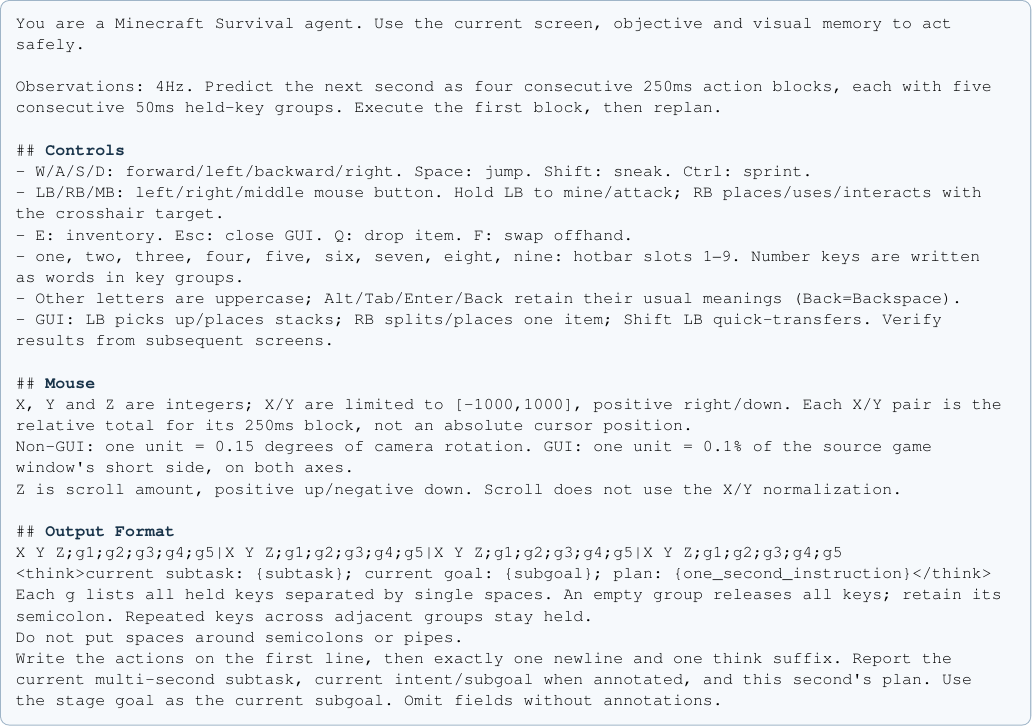}
    \caption{\textbf{Example Minecraft policy prompt.}}
    \label{fig:appendix_minecraft_prompt}
\end{figure*}

The Minecraft and OOD baseline sets are listed in \Cref{tab:mcu_results,tab:ood_results}.
They cover game control policies, VLM-based agents, world action models, and general-purpose foundation models.
For in-domain evaluation, \Cref{tab:fps_benchmark} compares general-purpose foundation models with 3A-VLA~\cite{zhou2026mainvla} trained on the corresponding games.
All general-purpose foundation models use the same prompts as PRISM. \Cref{fig:appendix_minecraft_prompt} shows the Minecraft policy prompt.

\subsection{Memory QA and ablation protocols}
\label{sec:appendix_memory_evaluation}

\noindent\textbf{Memory QA.}
Memory QA uses 500 samples from held-out AceAction-5M gameplay videos and their associated action sequences.
Full history frames, up to eight keyframes, text summary memory, and PRISM memory are provided to the same frozen Qwen3.5-4B QA decoder.
The text baseline stores up to seven descriptions of past video segments in a FIFO buffer and averages 433 history tokens on the QA samples.
Questions cover player experiences, scenes and locations, task progress, and task-related facts.

\noindent\textbf{Component ablations.}
The full-model scores come from the main evaluation in \cref{tab:mcu_results}.
We evaluate the ablated variants using the same MineDojo-300 protocol as in Appendix~\ref{sec:appendix_evaluation_protocols}, with three runs per task and equal weighting of all 300 tasks in the overall score.

In the \textit{w/o short-term memory tokens} variant (\cref{tab:component_ablations}), the Policy VLM reads only the long-term memory tokens.
ReMe-Former still updates both banks, so this ablation tests which states the policy reads. Overall success is 31.0\% with the eight long-term tokens and 44.5\% with all 16 tokens.
The fixed-EMA comparison in \cref{tab:appendix_fixed_ema} holds both VLM backbones and the 16-token readout fixed. Replacing fixed EMA with learned gates raises overall success from 42.2\% to 44.5\% and harvesting success from 19.3\% to 23.3\%.

\subsection{History representation baselines}
\label{sec:appendix_history_baselines}

\noindent\textbf{Controlled comparison.}
Qwen3.5-4B-SFT in \cref{tab:mcu_results} is the four-frame sliding-window baseline in \cref{tab:memory_representation_ablations}.
Before policy SFT, this baseline receives the same number of history-QA training examples as PRISM. The counts in \cref{tab:appendix_gameplay_qa} describe the gameplay portion of the QA corpus.
During policy SFT, all history variants use the same Qwen3.5-4B action backbone, instruction--action and auxiliary QA data, LASR objective, and number of optimizer updates.
History QA accounts for 5\% of this SFT mixture (Appendix~\ref{sec:appendix_training_settings}).
We construct their history inputs from the same source observations and allocate the same inference hardware to each variant.

The four-frame baseline feeds recent images directly to the policy. PRISM adds a separately parameterized Qwen3.5-4B memory VLM and supplies the policy with eight short-term and eight long-term tokens.
During policy SFT, ReMe-Former is frozen while the action policy and its memory adapter are trained.
The MineDojo-300 comparison (35.0\% vs.\ 44.5\% overall success) therefore measures the gain from adding the pretrained memory system as a whole. The component comparisons in Appendix~\ref{sec:appendix_memory_evaluation} examine how the memory readout and update rule contribute within that system.

\noindent\textbf{Single frame and sliding windows.}
The single-frame baseline uses only the current image as visual input, with no historical context.
Sliding-window baselines retain recent observations in windows of 2, 4, or 8 frames, discarding older frames as new observations arrive.

\noindent\textbf{Text summary memory.}
The text-summary baseline uses a two-frame sliding window and stores brief descriptions of video segments outside that window.
We generate a summary every 2\,s and retain at most seven summaries.
The policy reads both frames together with the stored summaries.
Its history token count includes both visual and summary tokens.

\noindent\textbf{Recurrent memory.}
$\mu$VLA~\cite{cherepanov2026muvla} introduces learnable memory tokens into OpenVLA-OFT and updates them recurrently through backbone self-attention for partially observable manipulation.
We adapt this recurrence to Qwen3.5-4B, using 64 historical memory tokens.

\noindent\textbf{Latent token aggregation.}
HAMLET~\cite{koo2026hamlet} encodes individual timesteps with learned moment tokens and aggregates them across time through a lightweight memory module for robotic manipulation.
We adapt its memory module to Qwen3.5-4B, representing history with four latent tokens.

\noindent\textbf{Keyframe memory.}
We use cosine similarity between vision-encoder features to discard redundant frames online.
We retain at most eight keyframes and use first-in, first-out (FIFO) eviction when adding a frame to a full buffer.

\noindent\textbf{Token accounting.}
Average history token counts exclude the current image frame, system prompt, and task instruction.
The single-frame baseline therefore uses zero history tokens; PRISM uses eight short-term and eight long-term memory tokens.

\section{Generalization to unseen games and embodied tasks}
\label{sec:appendix_unseen_games}

\subsection{Performance in other unseen games}
\label{sec:appendix_unseen_games_performance}

To assess transfer to additional games, we construct 50 tasks each in Rust, GTA~V, and Genshin Impact, covering combat, navigation, and interaction.
Each set comprises 30 short-horizon tasks and 20 long-horizon tasks with 2--5 subtasks each.
We run each task five times in closed loop and report the success rate over the resulting 250 trials per game.

As shown in \cref{tab:appendix_unseen_games}, PRISM achieves the highest success rate on all three games, exceeding the strongest baseline in each game.
The gains over Qwen3.5-4B-SFT, which uses the same policy training setup with a four-frame history, suggest that recurrent memory remains beneficial when the policy is deployed in unseen games.
\begin{table}[!ht]
    \centering
    \caption{\textbf{Closed-loop performance on three additional unseen games.} Success rates are percentages. Bold marks the best score in each column.}
    \label{tab:appendix_unseen_games}
    \footnotesize
    \setlength{\tabcolsep}{2pt}
    \renewcommand{\arraystretch}{1.15}
    \begin{tabular*}{\columnwidth}{@{\extracolsep{\fill}}lccc@{}}
        \toprule
        Model & Rust & GTA~V & Genshin Impact \\
        \midrule
        GPT-5.6 Sol~\cite{openai2026gpt56} & 20.8 & 25.6 & 28.0 \\
        DeepSeek-V4.1-Flash~\cite{deepseek2026v41flash} & 13.6 & 11.6 & 14.8 \\
        Qwen3.8-27B~\cite{qwen2026qwen38} & 8.4 & 10.8 & 5.2 \\
        3A-VLA~\cite{zhou2026mainvla} & 17.6 & 20.4 & 11.2 \\
        \midrule
        Qwen3.5-4B-SFT~\cite{qwen3.5} & 19.2 & 28.0 & 26.8 \\
        \textbf{PRISM (Ours)} & \textbf{24.8} & \textbf{31.2} & \textbf{32.4} \\
        \bottomrule
    \end{tabular*}
\end{table}

\subsection{Vision-and-language navigation examples}
\label{sec:appendix_unseen_vln_examples}

\begin{figure*}[!t]
\centering
\input{prism_history_qa_style}
\newcommand{\prismvlnstep}[1]{%
    \begin{minipage}[t]{\prismqaframewidth}
        \centering
        \strut#1\strut\par
    \end{minipage}}
\newcommand{\prismvlncase}[5]{%
    \begin{prismqacase}{#1}{RxR Follower}
        \prismqastrip{#2.jpg}{.12298}{#3}
        \prismqatext{prismQAQuestion}{\prismqabadge{prismQAQuestionBadge}{prismQADark}{I}}{#4}
        \prismqatext{prismQAAnswer}{\prismqabadge{prismQAAnswerBadge}{prismQAAnswerInk}{O}}{#5}
    \end{prismqacase}}

    \prismvlncase{Bathroom navigation}{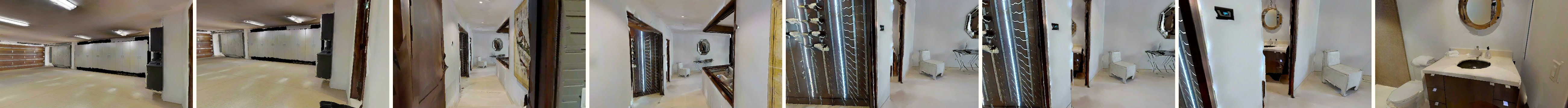}{%
        \prismvlnstep{Start in room}\hfill
        \prismvlnstep{Walk, turn left}\hfill
        \prismvlnstep{Cross doorway}\hfill
        \prismvlnstep{Approach chair}\hfill
        \prismvlnstep{Sidestep right}\hfill
        \prismvlnstep{Turn left}\hfill
        \prismvlnstep{Enter bathroom}\hfill
        \prismvlnstep{Stop}}{%
        You are facing towards an empty room, turn around and you can see an open door, pass through it. Get down the two steps and move forward towards the white coloured chair. Now turn slightly left and you can see an open door, enter through it. You are now in a bathroom facing towards the shower area and this is your destination.}{%
        Final distance to the goal: 0.27\,m. SPL: 0.79.}
    \caption{\textbf{Successful navigation to the bathroom.}}
    \label{fig:appendix_unseen_vln_case_one}

\medskip

    \prismvlncase{Kitchen and stair navigation}{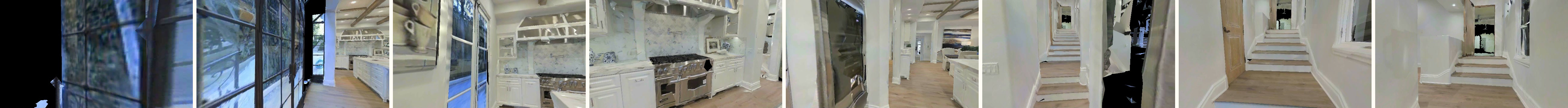}{%
        \prismvlnstep{Face glass wall}\hfill
        \prismvlnstep{Turn right}\hfill
        \prismvlnstep{Approach stove}\hfill
        \prismvlnstep{Turn at stove}\hfill
        \prismvlnstep{Pass refrigerator}\hfill
        \prismvlnstep{Turn to stairs}\hfill
        \prismvlnstep{Climb steps}\hfill
        \prismvlnstep{Stop near goal}}{%
        Right now you're facing a glass wall. Now turn right and move towards the stove which is in the kitchen. Now turn right and move towards the fridge at the corner, take a left turn and climb the two steps in front of you. You can see a window to your right and a door to your left and two steps in front of you, climb up the steps and stand in between the door and the window and it will be your end point.}{%
        Final distance to the goal: 1.01\,m. SPL: 0.54.}
    \caption{\textbf{Successful navigation through the kitchen to the stairs.}}
    \label{fig:appendix_unseen_vln_case_two}
\end{figure*}

PRISM transfers from game control to embodied vision-and-language navigation in Matterport3D without additional training on embodied navigation tasks.
As shown in \cref{fig:appendix_unseen_vln_case_one,fig:appendix_unseen_vln_case_two} and the supplementary demo video, PRISM successfully follows two multistep RxR instructions.
In the first rollout, the agent passes through a doorway, approaches the white chair, and turns into the bathroom.
In the longer rollout, it navigates past the stove and refrigerator before turning toward the stairs and climbing to the goal area.
Both rollouts illustrate how PRISM follows instructions that specify successive landmarks and turns across changing first-person views.

\section{Inference latency}
\label{sec:appendix_inference_latency}

By default, PRISM uses two GPUs, one for action generation and one for asynchronous memory updates.
At each decision, the Policy VLM reads the latest committed memory tokens while ReMe-Former processes new observations and completed controls.
\Cref{fig:appendix_inference_latency} shows stage timings on H20 hardware with batch size 1 and W8A8 quantization.
The policy generates a 250\,ms action chunk in 184.4\,ms on average (0.18\,s in \cref{tab:mcu_results}).
Including scheduling and return brings the policy path to 185.8\,ms.
A memory update takes 58.9\,ms on average, well within the 250\,ms control interval.
In this profile, memory updates complete during action generation and stay off the policy's critical path.

On a single GPU, action generation and memory updates run serially.
Adding the stage timings in \cref{fig:appendix_inference_latency} gives a total latency of 244.7\,ms for decisions with a memory update and 185.8\,ms for decisions between updates.
At the nominal cadence of one decision every 250\,ms and one memory update every 0.5\,s, these timings give a mean latency of 215.3\,ms per decision.
For comparison, conditioning the policy on 64 history frames takes 520\,ms per decision on average.

\par\medskip
\noindent\begin{minipage}{\columnwidth}
    \centering
    \captionsetup{type=figure}
    \includegraphics[width=\columnwidth]{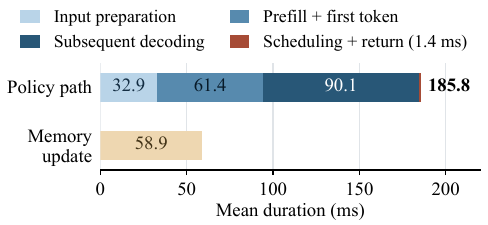}
    \caption{\textbf{Inference latency.} The policy bar stacks mean stage durations per decision. Input preparation covers image processing, encoding, adaptation, and assembly. The memory bar shows the mean duration per asynchronous update.}
    \label{fig:appendix_inference_latency}
\end{minipage}\par

\section{Memory diagnostics}
\label{sec:appendix_memory_diagnostics}

\subsection{Memory update interval sensitivity}
\label{sec:appendix_memory_update_intervals}

\begin{figure*}[!t]
    \centering
    \includegraphics[width=0.85\textwidth]{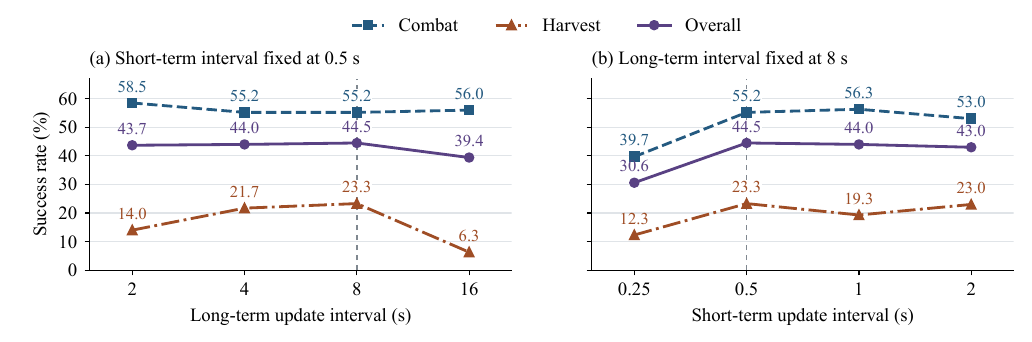}
    \caption{\textbf{Effect of memory update intervals on MineDojo-300.} (a) Long-term interval sweep with the short-term interval fixed at 0.5\,s. (b) Short-term interval sweep with the long-term interval fixed at 8\,s. Both horizontal axes use a base-2 logarithmic scale. The vertical dashed lines mark the default schedule, which is shown in both panels.}
    \label{fig:appendix_memory_update_intervals}
\end{figure*}

We vary one memory update interval at a time on MineDojo-300 (\cref{fig:appendix_memory_update_intervals}).
The default schedule, which updates short-term memory every 0.5\,s and long-term memory every 8\,s, achieves the highest overall success among the tested settings (44.5\%).
With a short-term interval of 0.25\,s, overall success is 30.6\%.
Extending the long-term interval from 8 to 16\,s reduces harvesting success from 23.3\% to 6.3\%.

\subsection{Comparison with fixed EMA}
\label{sec:appendix_fixed_ema}

ReMem-VLA~\cite{li2026rememvla} couples dual-level recurrent queries with a diffusion transformer (DiT) head for robot control.
A shared-backbone comparison requires adapting both interfaces to gameplay.
We replace PRISM's learned gates with fixed exponential moving averages (EMA), using 0.5 for both banks, the best value in ReMem-VLA's sweep.
The fixed-EMA and learned-gate variants use Qwen3.5-4B and 16 memory tokens.
Learned gating improves overall and harvesting success by 2.3 and 4.0 percentage points, respectively (\cref{tab:appendix_fixed_ema}).

\begin{table}[!ht]
    \centering
    \caption{\textbf{Memory variants on MineDojo-300.} Success rates are percentages.}
    \label{tab:appendix_fixed_ema}
    \small
    \begin{tabular}{lrrr}
        \toprule
        Variant & Combat & Harvest & Overall \\
        \midrule
        No gate & 53.5 & 14.0 & 40.3 \\
        Fixed EMA & 53.7 & 19.3 & 42.2 \\
        Learned gates (PRISM) & \textbf{55.2} & \textbf{23.3} & \textbf{44.5} \\
        \bottomrule
    \end{tabular}
\end{table}

\subsection{Qualitative memory analysis}
\label{sec:appendix_qualitative_analysis}

\begin{figure*}[!t]
    \centering
    \includegraphics[width=0.88\textwidth]{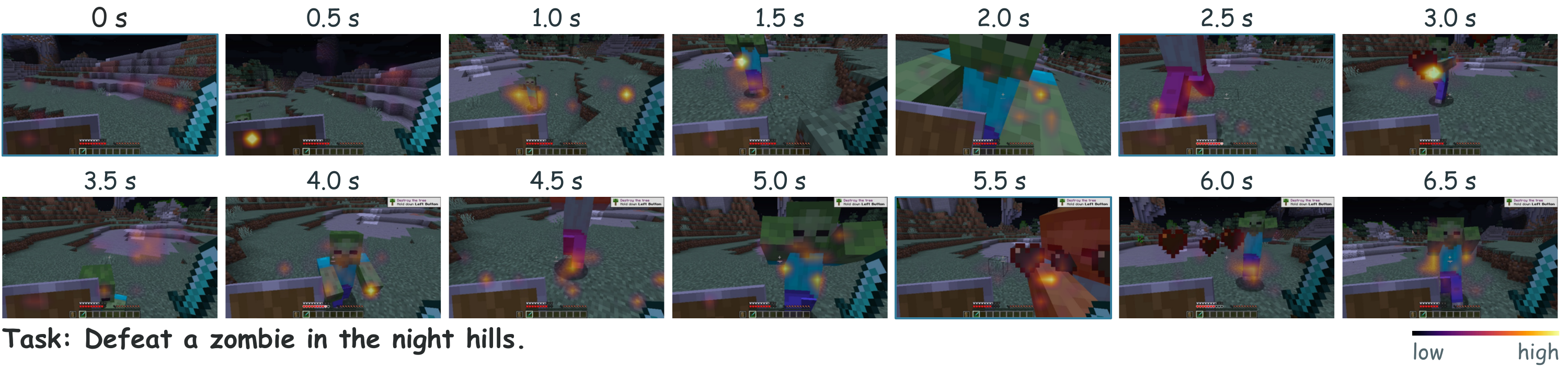}
    \caption{\textbf{Short-term memory attention during zombie combat.} Frames are sampled every 0.5\,s. Warmer colors indicate stronger attention.}
    \label{fig:qualitative_gameplay}
\end{figure*}

\noindent\textbf{Attention visualization.}
To inspect which visual tokens ReMe-Former reads during short-term compression, \cref{fig:qualitative_gameplay} shows the cross-attention of a short-term memory query during a Minecraft combat rollout.
We combine the visual attention maps using a normalized geometric mean and display the result on a shared color scale.
When the target zombie comes into view, the query concentrates its attention on the zombie.
This illustrates selective compression of task cues.

\subsection{Additional training ablations}
\label{sec:appendix_training_ablations}

We examine the contributions of the action prediction horizon and reasoning in LASR.
One variant uses a 250\,ms action target with chain-of-thought (CoT) supervision, and the other uses a 1\,s action-only target.
Full PRISM pairs a 1\,s action sequence with a reasoning suffix.
At inference, all variants generate one 250\,ms action block per decision.

As shown in \cref{tab:appendix_training_ablations}, full PRISM improves overall success by 9.9 percentage points over the 250\,ms CoT variant and by 6.6 points over the 1\,s action-only variant.
The longer target supervises successive controls as a sequence, and the suffix links those controls to the current subtask and action intent.
The gains in both combat and harvesting suggest that these two forms of supervision help the Policy VLM plan beyond its next action block.

\begin{table}[!ht]
    \centering
    \caption{\textbf{Ablation of action horizon and suffix reasoning on MineDojo-300.}
    Relative to full PRISM, the two variants shorten the training action target from 1\,s to 250\,ms or remove the chain-of-thought (CoT) suffix, respectively.
    At inference, all variants generate one 250\,ms action block per decision.
    We report success rates (\%).}
    \label{tab:appendix_training_ablations}
    \small
    \setlength{\tabcolsep}{3pt}
    \begin{tabular}{@{}p{.52\columnwidth}rrr@{}}
        \toprule
        Variant & Combat & Harvest & Overall \\
        \midrule
        250\,ms + CoT & 43.7 & 16.3 & 34.6 \\    
        1\,s action-only & 47.8 & 18.0 & 37.9 \\
        \midrule
        \textbf{PRISM (Ours)} & \textbf{55.2} & \textbf{23.3} & \textbf{44.5} \\
        \bottomrule
    \end{tabular}
\end{table}

\subsection{Memory horizon}
\label{sec:appendix_memory_horizon}

We evaluate how PRISM's recall of spatiotemporal evidence changes over time and varies with task relevance.
We construct 100 questions per relevance group, with examples in \cref{tab:appendix_memory_horizon_examples}.
PRISM answers each question from its continually updated memory at seven delays from 1 to 64\,s after the evidence was last visible.
We report the percentage of fully correct answers for each group at each delay.

\begin{figure}[!ht]
    \centering
    \includegraphics[width=\columnwidth]{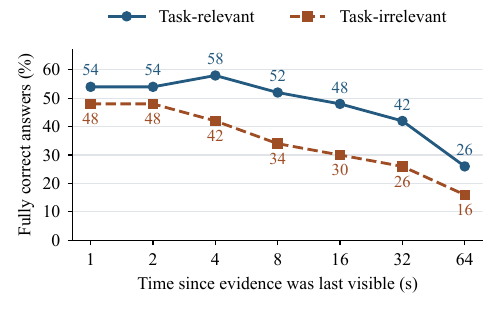}
    \caption{\textbf{Memory horizon by task relevance.} Each curve shows the percentage of fully correct answers across 100 questions. The horizontal axis uses a base-2 logarithmic scale.}
    \label{fig:appendix_memory_horizon}
\end{figure}

As shown in \cref{fig:appendix_memory_horizon}, task-relevant accuracy at 32\,s is 42\%, about 78\% of its 1\,s value.
The largest drop occurs from 32 to 64\,s, when accuracy falls to 26\%.
From 1 to 32\,s, accuracy declines by 12 percentage points for task-relevant questions and 22 for task-irrelevant questions, suggesting that PRISM learns which cues to retain and which to forget.

\begin{table}[!ht]
    \centering
    \caption{\textbf{Memory horizon QA examples.} Relevance is defined with respect to the task instruction.}
    \label{tab:appendix_memory_horizon_examples}
    \footnotesize
    \setlength{\tabcolsep}{2pt}
    \renewcommand{\arraystretch}{1.15}
    \begin{tabular*}{\columnwidth}{@{\extracolsep{\fill}}l>{\raggedright\arraybackslash}p{.78\columnwidth}@{}}
        \toprule
        \multicolumn{2}{@{}l}{\textbf{Task-relevant evidence}} \\
        \midrule
        Instruction & Retreat along the street and observe the surrounding buildings. \\
        Question & Where did I move after turning off the street during the retreat? \\
        Reference & Behind a low concrete wall. \\
        \midrule
        \multicolumn{2}{@{}l}{\textbf{Task-irrelevant evidence}} \\
        \midrule
        Instruction & Drive the car across the fields to reach the distant building complex and park there. \\
        Question & While I was driving the car through the tall grass toward the buildings, what large object did I pass on the left side of the car? \\
        Reference & A haystack was on the left side of the car. \\
        \bottomrule
    \end{tabular*}
\end{table}

\subsection{Memory shuffling}
\label{sec:appendix_memory_shuffling}

To test whether memory content influences action selection, we compare matched and shuffled memory on MineDojo-300.
The matched condition supplies the short- and long-term states from the current trajectory.
In the shuffled condition, the Policy VLM reads a randomly sampled pair of short- and long-term states from a rollout of a different task.
The swap occurs at policy readout, and ReMe-Former continues to update each trajectory's own memory.
The matched and shuffled conditions use the same policy checkpoint, evaluation seeds, and memory-token budget.

As shown in \cref{tab:appendix_memory_shuffling}, cross-task shuffling lowers overall success by 16.1 percentage points, with drops of 18.7 points in combat and 11.0 in harvesting.
The decline in both categories indicates that the Policy VLM uses task-aligned information stored in memory to guide its actions.

\begin{table}[!ht]
    \centering
    \caption{\textbf{Memory shuffling on MineDojo-300.} Success rates are percentages. The no-memory scores come from the component ablations in \cref{tab:component_ablations}.}
    \label{tab:appendix_memory_shuffling}
    \small
    \begin{tabular}{lrrr}
        \toprule
        Memory condition & Combat & Harvest & Overall \\
        \midrule
        Matched memory (PRISM) & 55.2 & 23.3 & 44.5 \\
        Cross-task shuffled memory & 36.5 & 12.3 & 28.4 \\
        No memory & 38.5 & 12.0 & 29.7 \\
        \bottomrule
    \end{tabular}
\end{table}

\section{Visual analysis}
\label{sec:appendix_visual_analysis}

\subsection{History QA examples}
\label{sec:appendix_history_qa_examples}

As shown in \cref{fig:appendix_history_qa_examples}, history QA supervises recall of recent events and longer sequences.
The QA decoder reads short-term memory for questions about recent actions or the time and location of an enemy encounter.
For longer histories, it reads both memory banks to distinguish completed mining steps from the current subtask or reconstruct a route from earlier landmarks.

The egocentric examples in \cref{fig:appendix_real_history_qa_examples} use the same QA format on two windows that end at the same point in a kitchen video.
The short-history question asks what food was moved and where it was placed.
The long-history question asks for the sequence of actions from using a phone to putting food in the bowl.

\begingroup
\definecolor{prismQACard}{HTML}{FFFBF5}
\definecolor{prismQAOutline}{HTML}{34678F}
\definecolor{prismQATime}{HTML}{FADEC8}
\definecolor{prismQATimeOutline}{HTML}{D8906D}
\definecolor{prismQAQuestion}{HTML}{DFEDF6}
\definecolor{prismQAQuestionBadge}{HTML}{B9D9EB}
\definecolor{prismQAAnswer}{HTML}{FBEBDD}
\definecolor{prismQAAnswerBadge}{HTML}{F4D1B9}
\definecolor{prismQADark}{HTML}{183349}
\definecolor{prismQAAnswerInk}{HTML}{81482F}

\newtcbox{\prismqatimepill}{on line, boxsep=0pt, boxrule=.28pt, arc=3pt,
    left=3pt, right=3pt, top=.35pt, bottom=.35pt,
    colback=prismQATime, colframe=prismQATimeOutline,
    fontupper=\sffamily\scriptsize\bfseries}
\newtcbox{\prismqabadge}[2]{on line, boxsep=0pt, boxrule=0pt, arc=3pt,
    left=2.8pt, right=2.8pt, top=.5pt, bottom=.5pt,
    colback=#1, colframe=#1, coltext=#2, fontupper=\sffamily\footnotesize\bfseries}

\newenvironment{prismqacase}[2]{%
    \begin{tcolorbox}[colback=prismQACard,colframe=prismQAOutline,
        boxrule=.38pt,arc=5.5pt,boxsep=0pt,left=4pt,right=4pt,top=3pt,bottom=3pt,
        before skip=0pt,after skip=0pt]
    \sffamily\footnotesize
    \setlength{\parskip}{0pt}%
    \noindent\textcolor{prismQADark}{\textbf{#1}}%
    \ifstrempty{#2}{}{\hfill\prismqatimepill{#2}}\par
    \vspace{2pt}%
}{\end{tcolorbox}}

\newcommand{\prismqaframewidth}{}
\newcommand{\prismqatime}[1]{\makebox[\prismqaframewidth][c]{\prismqatimepill{$#1$\,s}}}
\newcommand{\prismqastrip}[3]{%
    \noindent\includegraphics[width=\linewidth]{#1}\par
    \renewcommand{\prismqaframewidth}{#2\linewidth}%
    \noindent#3\par
}
\newcommand{\prismqatext}[3]{%
    \begin{tcolorbox}[colback=#1,colframe=#1,boxrule=0pt,arc=4pt,boxsep=0pt,
        left=3pt,right=3pt,top=1.1pt,bottom=1.1pt,before skip=1.4pt,after skip=0pt]
    \raggedright
    \noindent\hangindent=2em\hangafter=1\makebox[2em][l]{#2}#3\par
    \end{tcolorbox}%
}
\newcommand{\prismqaquestion}[1]{%
    \prismqatext{prismQAQuestion}{\prismqabadge{prismQAQuestionBadge}{prismQADark}{Q}}{#1}}
\newcommand{\prismqaanswer}[1]{%
    \prismqatext{prismQAAnswer}{\prismqabadge{prismQAAnswerBadge}{prismQAAnswerInk}{A}}{#1}}

\begin{figure*}[!t]
    \begin{prismqacase}{(a) Minecraft · Immediate behavior}{Short history (1\,s)}
        \prismqastrip{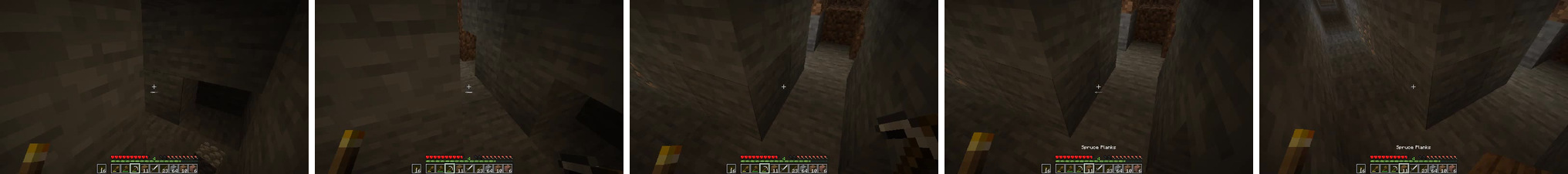}{.19685}{%
            \prismqatime{-1}\hfill\prismqatime{-0.75}\hfill\prismqatime{-0.5}\hfill\prismqatime{-0.25}\hfill\prismqatime{0}}
        \prismqaquestion{What did I do in the last second?}
        \prismqaanswer{In an underground mine tunnel, I use an iron pickaxe to mine the stone blocks ahead, while moving right and stepping back to adjust my position and turning my view left, then walk toward the passage with torches and switch the hotbar from the iron pickaxe to spruce planks.}
    \end{prismqacase}

    \vspace{4pt}
    \begin{prismqacase}{(b) Minecraft · Task progress}{Long history (51\,s)}
        \prismqastrip{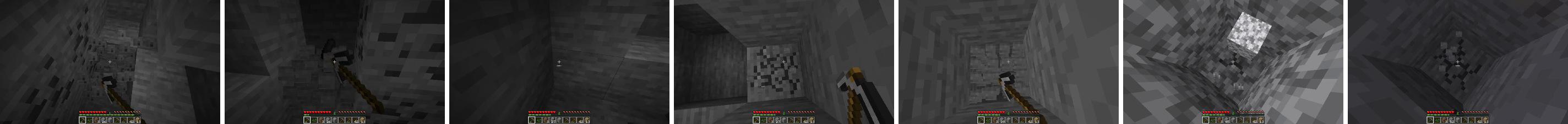}{.14045}{%
            \prismqatime{-51}\hfill\prismqatime{-47}\hfill\prismqatime{-43}\hfill\prismqatime{-35}\hfill\prismqatime{-23}\hfill\prismqatime{-11}\hfill\prismqatime{0}}
        \prismqaquestion{Which steps have I completed, and what is my current subtask?}
        \prismqaanswer{I turned left in the tunnel, mined coal ore and stone with an iron pickaxe, and picked up the drops. I moved through the cave, jumped forward, and looked up at the shaft opening. I then faced forward again and mined a passage ahead. I am now digging down the shaft, breaking coal ore and stone beneath me one layer at a time.}
    \end{prismqacase}

    \vspace{4pt}
    \begin{prismqacase}{(c) Peacekeeper Elite · Enemy encounter}{Short history (4\,s)}
        \prismqastrip{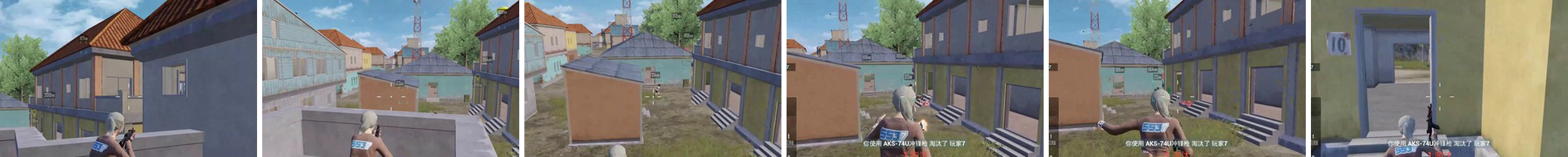}{.16393}{%
            \prismqatime{-4}\hfill\prismqatime{-3}\hfill\prismqatime{-2}\hfill\prismqatime{-1.25}\hfill\prismqatime{-1}\hfill\prismqatime{0}}
        \prismqaquestion{Did you encounter enemies in this history? Where, how long ago, and did you engage in combat?}
        \prismqaanswer{Yes, I encountered an enemy approximately 1 second ago in front of a building slightly to the right of the center of the screen and engaged them, and I have now killed them.}
    \end{prismqacase}

    \vspace{4pt}
    \begin{prismqacase}{(d) Peacekeeper Elite · Route and landmarks}{Long history (56\,s)}
        \prismqastrip{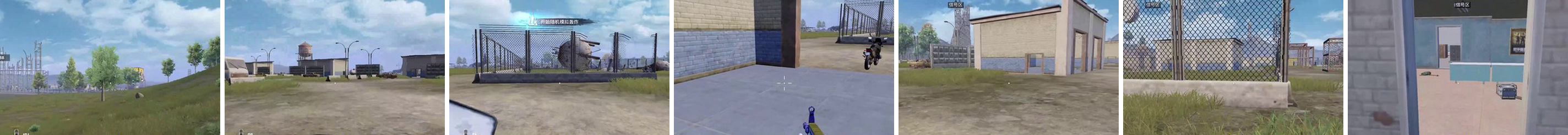}{.14045}{%
            \prismqatime{-56}\hfill\prismqatime{-48}\hfill\prismqatime{-44}\hfill\prismqatime{-36}\hfill\prismqatime{-32}\hfill\prismqatime{-16}\hfill\prismqatime{0}}
        \prismqaquestion{Describe the movement route and what was seen along the way during this longer history.}
        \prismqaanswer{I drove along the grassy slope, passed through a barbed wire fence to enter the industrial area, and could see a distant water tower and metal tower frames along the way. I then turned right and drove into the blue gate of a gray building. After getting out, I moved through an indoor corridor and entered an outdoor open area via the exit on the right. I moved toward and entered a beige building on the right, then left it, passed through a brick wall doorway to enter another indoor area. Finally, I left the building again, passed through a barbed wire fence to enter an open area, advanced along the exterior wall of a blue and white building, and passed through a door frame to enter indoors. After exiting the building, I moved toward the entrance of a gray brick house directly ahead.}
    \end{prismqacase}

    \vspace{3pt}
    \caption{\textbf{Gameplay history QA training examples.} Frames are shown in chronological order, with time measured relative to the QA anchor at 0\,s. The questions and answers are the original English training annotations. Samples (a) and (c) read short-term memory, and samples (b) and (d) read both memory banks. The full task instruction also conditions samples (b)--(d).}
    \label{fig:appendix_history_qa_examples}
\end{figure*}

\begin{figure*}[!tp]
    \begin{prismqacase}{(a) Egocentric kitchen · Object transfer}{Short history (8\,s)}
        \prismqastrip{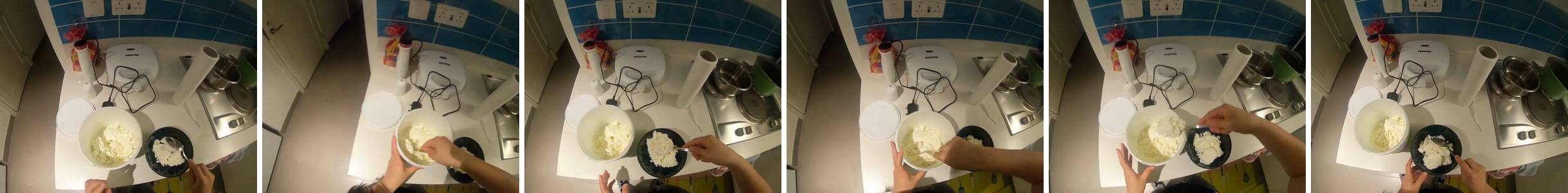}{.16393}{%
            \prismqatime{-8}\hfill\prismqatime{-6}\hfill\prismqatime{-5}\hfill\prismqatime{-3}\hfill\prismqatime{-1}\hfill\prismqatime{0}}
        \prismqaquestion{What did I move with the spoon in the last eight seconds, and where did I put it?}
        \prismqaanswer{I scooped white food from the larger light-colored container and put it into the dark blue bowl.}
    \end{prismqacase}

    \vspace{4pt}
    \begin{prismqacase}{(b) Egocentric kitchen · Activity sequence}{Long history (59.5\,s)}
        \prismqastrip{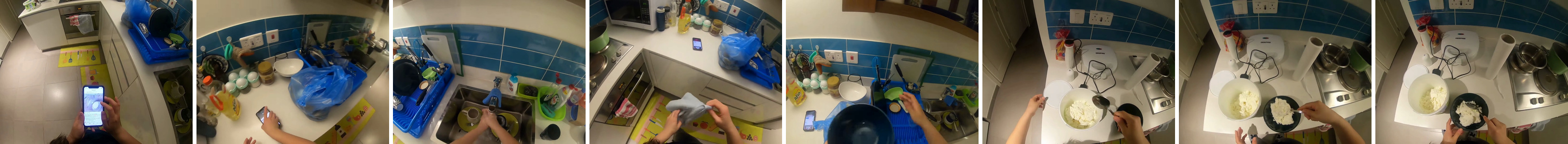}{.12285}{%
            \prismqatime{-59.5}\hfill\prismqatime{-43}\hfill\prismqatime{-38}\hfill\prismqatime{-27.5}\hfill\prismqatime{-19.5}\hfill\prismqatime{-15}\hfill\prismqatime{-5}\hfill\prismqatime{0}}
        \prismqaquestion{What did I do from using my phone to putting food in the bowl?}
        \prismqaanswer{I set my phone on the counter, rinsed my hands at the sink, and dried them with a gray towel. I picked up a dark blue bowl from beside the sink and brought it to the counter by the stove. I lifted the lid from a larger container and spooned some of the white food into the blue bowl.}
    \end{prismqacase}

    \vspace{3pt}
    \caption{\textbf{Real-world history QA examples.} We constructed both questions and answers from the actions visible in the same egocentric kitchen video. The filmstrips show different history windows ending at the shared QA anchor (0\,s).}
    \label{fig:appendix_real_history_qa_examples}
\end{figure*}
\endgroup

\subsection{Gameplay rollouts}

\begin{figure*}[!tp]
    \centering
    \input{prism_history_qa_style}
    \newcommand{\prismrolloutstep}[1]{%
        \begin{minipage}[t]{\prismqaframewidth}
            \centering\strut#1\strut\par
        \end{minipage}}
    \newcommand{\prismrolloutinstruction}[1]{%
        \prismqatext{prismQAQuestion}{\prismqabadge{prismQAQuestionBadge}{prismQADark}{I}}{#1}\smallskip}

    \begin{prismqacase}{(a) Red-brick building}{Peacekeeper Elite}
        \prismrolloutinstruction{Enter the red-brick building through its main entrance and climb the stairs to the second floor.}
        \prismqastrip{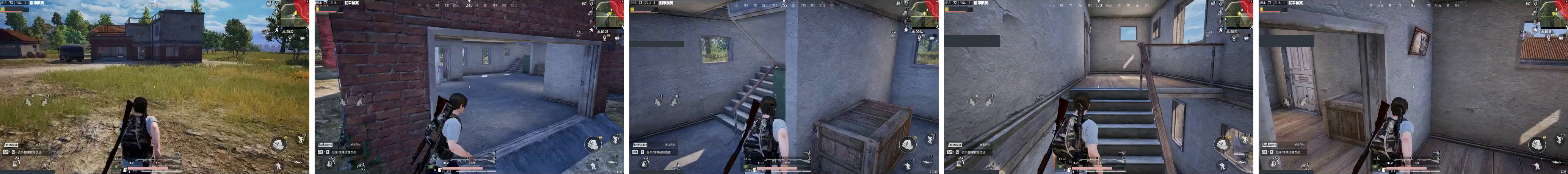}{.19729}{%
            \prismrolloutstep{Approach building}\hfill
            \prismrolloutstep{Enter building}\hfill
            \prismrolloutstep{Locate stairs}\hfill
            \prismrolloutstep{Climb stairs}\hfill
            \prismrolloutstep{Reach second floor}}
    \end{prismqacase}

    \vspace{4pt}
    \begin{prismqacase}{(b) Blue warehouse}{Peacekeeper Elite}
        \prismrolloutinstruction{Climb to the second-floor platform, vault the railing, and enter the blue warehouse.}
        \prismqastrip{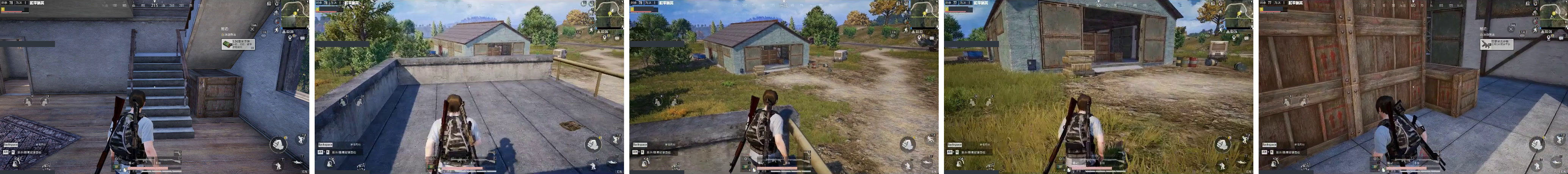}{.19729}{%
            \prismrolloutstep{Approach stairs}\hfill
            \prismrolloutstep{Reach upper platform}\hfill
            \prismrolloutstep{Vault railing}\hfill
            \prismrolloutstep{Approach warehouse}\hfill
            \prismrolloutstep{Enter warehouse}}
    \end{prismqacase}

    \vspace{4pt}
    \begin{prismqacase}{(c) Yellow building}{Peacekeeper Elite}
        \prismrolloutinstruction{Turn right and move toward the yellow two-story building. Once there, crouch and shoot the red-clad enemy at the entrance.}
        \prismqastrip{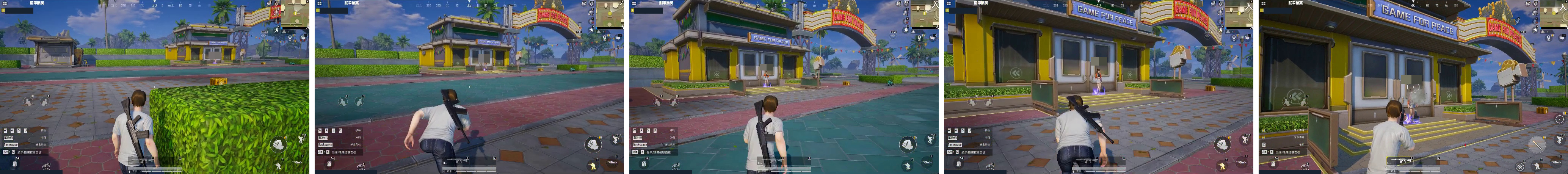}{.19729}{%
            \prismrolloutstep{Turn right}\hfill
            \prismrolloutstep{Cross the plaza}\hfill
            \prismrolloutstep{Approach entrance}\hfill
            \prismrolloutstep{Crouch near entrance}\hfill
            \prismrolloutstep{Fire at target}}
    \end{prismqacase}

    \caption{\textbf{Instruction-following rollouts in Peacekeeper Elite.} Each row shows the task instruction (I) and five gameplay frames in temporal order, with the corresponding actions labeled below.}
    \label{fig:appendix_successful_rollouts}
\end{figure*}

\Cref{fig:appendix_successful_rollouts} shows three PRISM rollouts in Peacekeeper Elite.
PRISM reaches the second floor of a red-brick building in (a) and vaults a railing before entering a blue warehouse in (b).
In (c), it turns toward a yellow two-story building, crouches near the entrance, and shoots at the red-clad target.

\begin{figure*}[!tp]
    \centering
    \input{prism_history_qa_style}
    \newcommand{\prismminedojostep}[1]{%
        \makebox[\prismqaframewidth][c]{\strut#1}}
    \newcommand{\prismminedojolane}[6]{%
        \noindent#1\par
        \vspace{1pt}%
        \prismqastrip{minedojo_#2.jpg}{.19672}{%
            \prismminedojostep{Initial view}\hfill
            \prismminedojostep{#3}\hfill
            \prismminedojostep{#4}\hfill
            \prismminedojostep{#5}\hfill
            \prismminedojostep{\textbf{#6}}}}
    \newcommand{\prismminedojoprism}{%
        \prismqabadge{prismQAQuestionBadge}{prismQADark}{PRISM}}
    \newcommand{\prismminedojogamewam}{%
        \prismqabadge{prismQAAnswerBadge}{prismQAAnswerInk}{GameWAM}}

    \begin{prismqacase}{(a) Harvest a log with a diamond axe}{}
        \prismminedojolane{\prismminedojoprism}{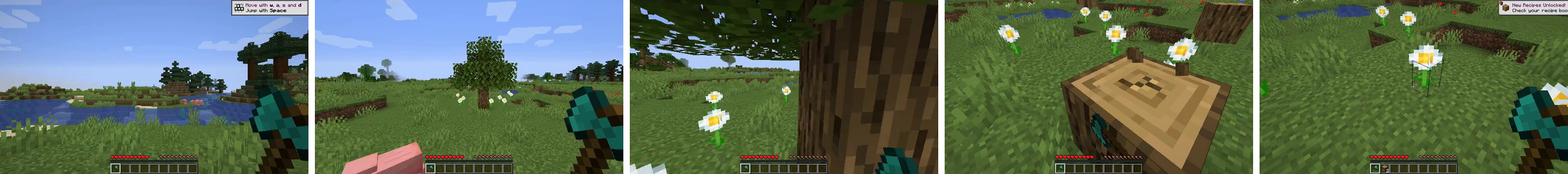}{Approach tree}{Reach trunk}{Chop trunk}{Log collected}
        \smallskip
        \prismminedojolane{\prismminedojogamewam}{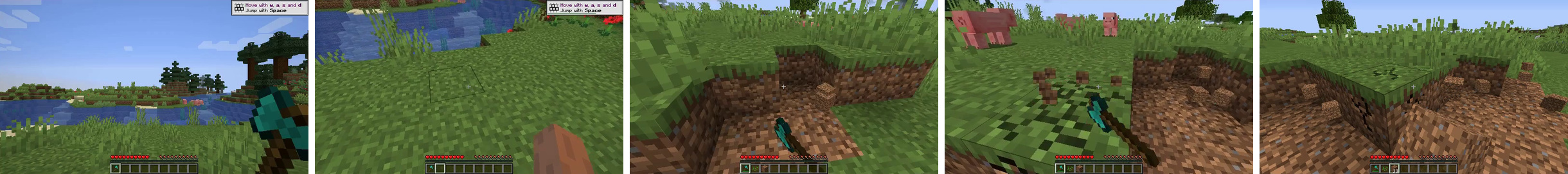}{Look down near shore}{Dig soil}{Stay in pit}{Time limit reached}
    \end{prismqacase}

    \vspace{4pt}
    \begin{prismqacase}{(b) Harvest a log by hand}{}
        \prismminedojolane{\prismminedojoprism}{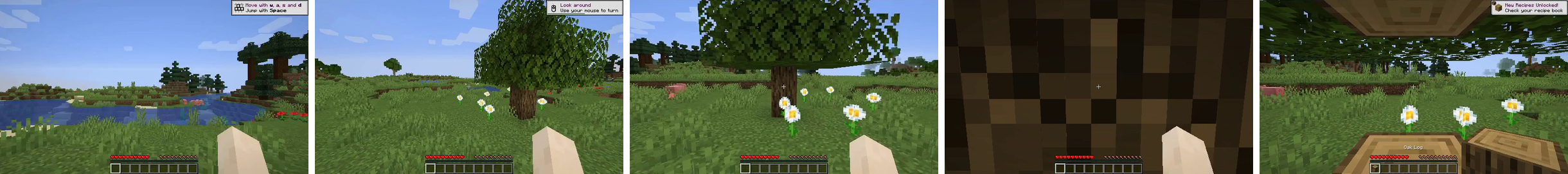}{Approach tree}{Line up with trunk}{Punch trunk}{Log collected}
        \smallskip
        \prismminedojolane{\prismminedojogamewam}{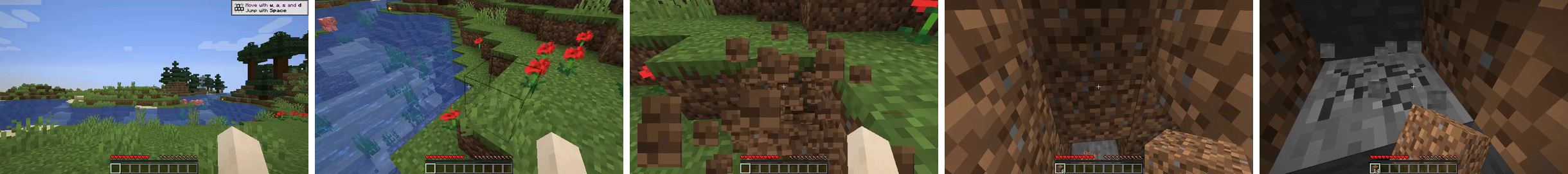}{Move along riverbank}{Dig soil}{Dig deeper}{Time limit reached}
    \end{prismqacase}

    \vspace{4pt}
    \begin{prismqacase}{(c) Collect milk from a cow}{}
        \prismminedojolane{\prismminedojoprism}{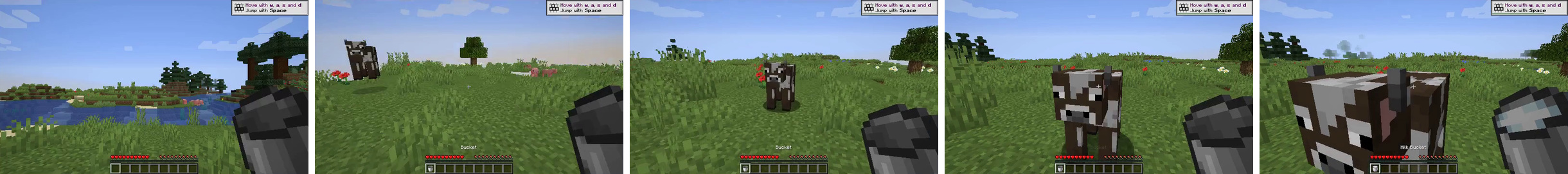}{Turn toward cow}{Approach cow}{Reach cow}{Bucket filled}
        \smallskip
        \prismminedojolane{\prismminedojogamewam}{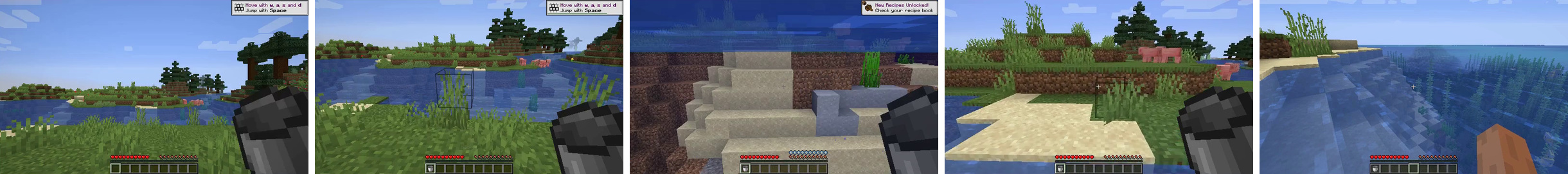}{Approach water}{Enter water}{Reach bank}{Time limit reached}
    \end{prismqacase}

    \caption{\textbf{Matched harvesting rollouts in MineDojo-300.} Each pair begins at the same position and orientation. Frames are selected independently for each policy and show the initial view, intermediate actions, and task outcome from left to right.}
    \label{fig:appendix_minedojo_rollouts}
\end{figure*}

MineDojo-300 tasks typically span longer horizons than the atomic tasks in MCU.
Targets often lie outside the initial view, and instructions can leave intermediate steps implicit, requiring the policy to break down the goal, locate the target, and track progress across observations.
As shown in \cref{fig:appendix_minedojo_rollouts}, PRISM and GameWAM~\cite{guo2026gamewam} start from the same position and orientation in each of the three harvesting trials.
PRISM finds a tree and collects a log in both logging trials, and turns toward the cow before filling its bucket in the third.
GameWAM digs near the river or moves into the water, reaching the time limit in all three trials.
This advantage extends to the benchmark results in \cref{tab:mcu_results}, where PRISM outperforms GameWAM by a wider margin on MineDojo-300 than on MCU All.

\begin{figure*}[!tp]
    \centering
    \input{prism_history_qa_style}
    \newcommand{\prismruststep}[1]{%
        \makebox[\prismqaframewidth][c]{\strut#1}}
    \newcommand{\prismrustinstruction}[1]{%
        \prismqatext{prismQAQuestion}{\prismqabadge{prismQAQuestionBadge}{prismQADark}{I}}{#1}\smallskip}

    \begin{prismqacase}{(a) Chopping a tree}{Rust}
        \prismrustinstruction{Go to a tree and chop it with the axe.}
        \prismqastrip{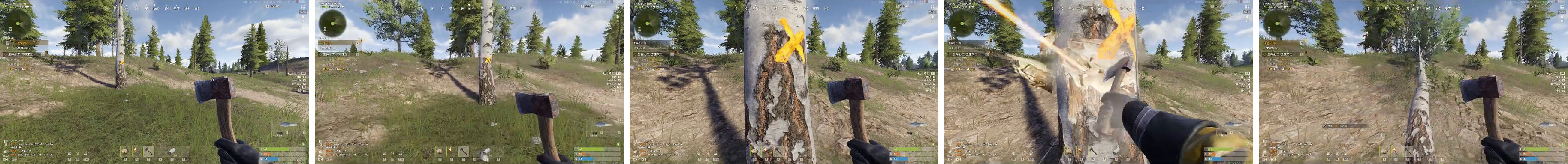}{.19694}{%
            \prismruststep{Tree in view}\hfill
            \prismruststep{Approach tree}\hfill
            \prismruststep{Align with trunk}\hfill
            \prismruststep{Strike trunk}\hfill
            \prismruststep{Tree falls}}
    \end{prismqacase}

    \vspace{4pt}
    \begin{prismqacase}{(b) Striking a boulder}{Rust}
        \prismrustinstruction{Go to the stone and hit it with the axe.}
        \prismqastrip{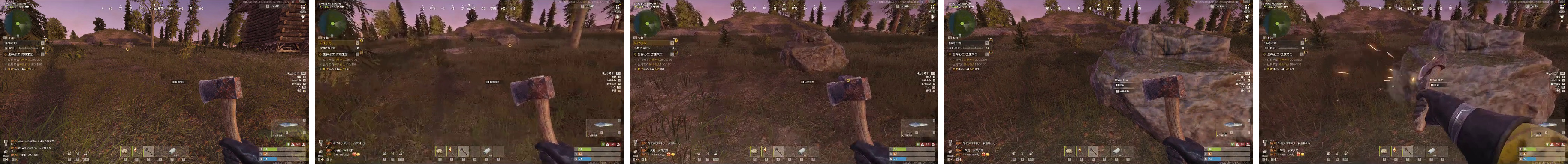}{.19694}{%
            \prismruststep{Initial view}\hfill
            \prismruststep{Cross field}\hfill
            \prismruststep{Approach boulder}\hfill
            \prismruststep{Reach boulder}\hfill
            \prismruststep{Strike boulder}}
    \end{prismqacase}

    \caption{\textbf{Resource-gathering rollouts in Rust.} Each row shows the task instruction (I) and five gameplay frames in temporal order.}
    \label{fig:appendix_rust_rollouts}
\end{figure*}

As shown in \cref{fig:appendix_rust_rollouts}, PRISM generalizes to resource-gathering tasks in Rust, an out-of-domain game.
It approaches a tree and repeatedly strikes the trunk until it falls.
In the second rollout, PRISM crosses the open terrain to reach a boulder and strikes it with the equipped axe.
The supplementary demo video includes gameplay rollouts in Peacekeeper Elite, Rust, Minecraft, and ViZDoom.

\begin{figure*}[!tp]
    \centering
    \input{prism_history_qa_style}
    \newcommand{\prismdoomstep}[1]{%
        \begin{minipage}[t]{\prismqaframewidth}
            \centering\strut#1\strut\par
        \end{minipage}}
    \newcommand{\prismdoominstruction}[1]{%
        \prismqatext{prismQAQuestion}{\prismqabadge{prismQAQuestionBadge}{prismQADark}{I}}{#1}\smallskip}

    \begin{prismqacase}{(a) My Way Home}{ViZDoom-10}
        \prismdoominstruction{Explore the maze and reach the green armor before time runs out.}
        \prismqastrip{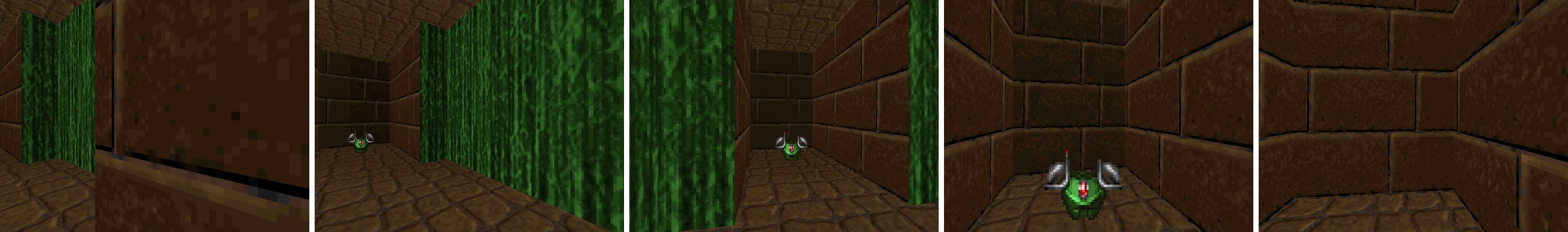}{.19729}{%
            \prismdoomstep{Turn at corner}\hfill
            \prismdoomstep{Locate green armor}\hfill
            \prismdoomstep{Enter alcove}\hfill
            \prismdoomstep{Approach armor}\hfill
            \prismdoomstep{Collect armor}}
    \end{prismqacase}

    \vspace{4pt}
    \begin{prismqacase}{(b) Deadly Corridor}{ViZDoom-10}
        \prismdoominstruction{Fight through the corridor and reach the green armor at the far end while staying alive.}
        \prismqastrip{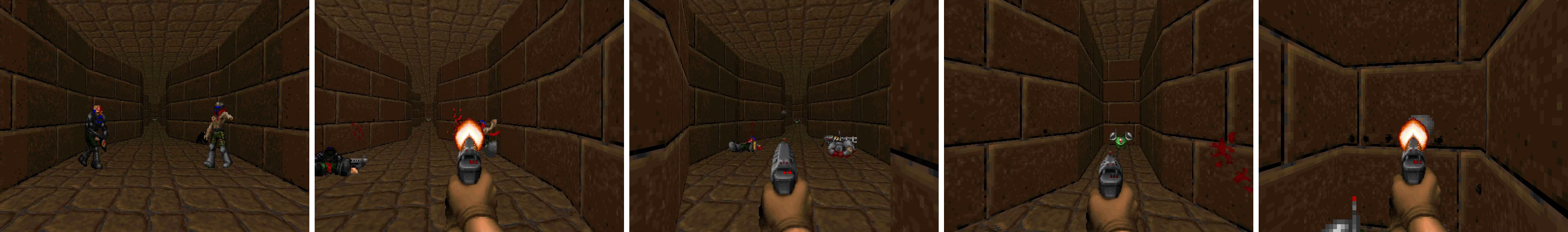}{.19729}{%
            \prismdoomstep{Face enemies}\hfill
            \prismdoomstep{Fire down corridor}\hfill
            \prismdoomstep{Advance past enemies}\hfill
            \prismdoomstep{Approach armor}\hfill
            \prismdoomstep{Reach armor}}
    \end{prismqacase}

    \caption{\textbf{Navigation and combat rollouts in ViZDoom-10.} Each row shows the task instruction (I) and five first-person observations in temporal order, with the corresponding actions labeled below.}
    \label{fig:appendix_vizdoom_rollouts}
\end{figure*}

\Cref{fig:appendix_vizdoom_rollouts} illustrates navigation and combat in ViZDoom-10. In \textit{My Way Home}, PRISM turns through the maze, locates the green armor in an alcove, and collects it. In \textit{Deadly Corridor}, it fires at enemies while advancing and reaches the armor at the far end.

\end{document}